\documentclass{article}

\usepackage[preprint]{neurips_2026/neurips_2026}

\usepackage[utf8]{inputenc} 
\usepackage[T1]{fontenc}    
\usepackage{amsmath}        
\usepackage{amsfonts}       
\usepackage{booktabs}       
\usepackage{float}          
\usepackage{graphicx}
\usepackage{array}
\newcolumntype{C}[1]{>{\centering\arraybackslash}p{#1}}
\usepackage{url}            
\usepackage{nicefrac}       
\usepackage{microtype}      
\usepackage{xcolor}         
\usepackage{hyperref}       

\graphicspath{{images/}{tables/}}

\newcommand{\fakebold}[1]{%
\ooalign{$#1$\cr\hidewidth\kern0.4pt$#1$\hidewidth\cr}%
}

\newcommand{\ScoreMatch}{\mathrm{DI}\text{-}\mathrm{match}}
\newcommand{\ScoreDisc}{\mathrm{DI}\text{-}\mathrm{disc}}
\newcommand{\MMD}{\operatorname{MMD}}

\title{DISTINCTA: Separating Distribution Matching\\from Discovery in Crystal Generation}

\author{%
  Andrey Okhotin\textsuperscript{*} \\
  HSE University \\
  \texttt{ohotin@hse.ru} \\
  \And
  Dmitry Vetrov \\
  Constructor University of Bremen \\
  \texttt{dvetrov@constructor.university} \\
  \And
  Mikhail Lazarev\textsuperscript{*} \\
  HSE University \\
  \texttt{mvlazarev@hse.ru} \\
  \AND
  \textsuperscript{*}Equal contribution
}

\begin{document}

\maketitle

\begin{abstract}
Classical generative metrics (Fr\'echet Inception Distance, kernel MMD, and related feature-space distances) score how well a model matches a target distribution.
Discovery needs something else: valid samples that go beyond the training support.
We call this tension the \emph{generative discovery dilemma}: matching and discovery agree on what stability means, but disagree on the pass fraction they reward and on the desired shape of the distribution of crystals that pass those checks, so evaluation must declare the aim.
Crystal stability itself has several forms (hull, phonons, finite temperature), yet common yields reduce it to one energy-above-hull bit.
DISTINCTA scores the two aims separately as $\ScoreMatch$ and $\ScoreDisc$ under a shared multi-probe stability panel and shared set-level comparison: $\ScoreMatch$ rewards corpus-like pass rates and shapes, while $\ScoreDisc$ rewards many distinct novel stables.
On ten MP-20 checkpoints, plus a two-model Alex-MP-20 case study, matching, discovery, and CHGNet S.U.N.\ disagree: which generator leads depends on purpose and on how we define crystal similarity.

\end{abstract}

\section{Introduction}
\label{sec:introduction}

Classical generative metrics score agreement with a target distribution: Fr\'echet Inception Distance (FID)~\mbox{\citep{heusel2017gans}}, Inception Score~\mbox{\citep{salimans2016improved}}, kernel maximum mean discrepancy (MMD)~\mbox{\citep{gretton2012kernel}}, and precision--recall in feature space~\mbox{\citep{sajjadi2018assessing,kynkaanniemi2019improved}}.
Under that view, a good generator covers what the data already contain.
Discovery adds a competing goal: useful mass beyond the training support, while samples stay valid under domain filters~\mbox{\citep{jain2013commentary,park2024has,de2025generative}}.
In crystal generation the stable, unique, and novel (S.U.N.) rate~\mbox{\citep{zeni2025generative}} is the usual step toward that goal, and many models are tuned to raise it~\mbox{\citep{kazeevwyckoff,betala2025lemat,negishi2026continuous}}.

Matching versus discovery is a fidelity versus novelty tension.
For discovery-oriented generators we treat it as a decision-defining split: the \emph{generative discovery dilemma}.
Both aims use the same notion of stability, but they disagree on the fraction of materials that should pass each stability test and on the desired shape of the generated distribution: matching wants pass rates and shapes of crystals that pass those checks to stay close to the training corpus, while discovery wants as many distinct novel stables as possible.
A fair comparison therefore keeps the same stability checks and the same notion of structural similarity for both aims, then applies different combination rules.
Task-conditioned mode coverage is out of scope.

Both aims need \emph{stability}, which for crystals includes thermodynamic, dynamical (phonon), and finite-temperature checks that are not interchangeable~\mbox{\citep{de2025generative,loew2025universal,han2025phononbench}}, yet common yields reduce stability to one hull bit~\mbox{\citep{zeni2025generative,betala2025lemat}}.
Section~\ref{sec:benchmark} defines DISTINCTA as that shared-instrument, aim-split protocol; Section~\ref{sec:related-work} situates existing metrics; Section~\ref{sec:experiments} shows that the same checkpoint can lead under one aim and sit mid-table under the other.

Contributions:
\begin{itemize}
    \item A clear statement of the \emph{generative discovery dilemma}: matching and discovery agree on what stability is, but disagree on pass fractions and on the desired shape of crystals that pass the checks, so they must not be collapsed into one scalar.
    \item DISTINCTA, which scores the two aims separately under a shared multi-probe stability panel and shared set-level comparisons of crystal similarity, with explicit combination rules ($\ScoreMatch$, $\ScoreDisc$).
    \item An empirical study of public checkpoints showing that matching, discovery, and CHGNet S.U.N.\ rank the same dumps differently, and that which generator leads depends on purpose and on how we define crystal similarity.
\end{itemize}

\section{Two aims, two scores}
\label{sec:benchmark}

\subsection{Aims and shared setup}
\label{sec:skeleton}

\begin{figure}[t]
\centering
\includegraphics[width=\textwidth]{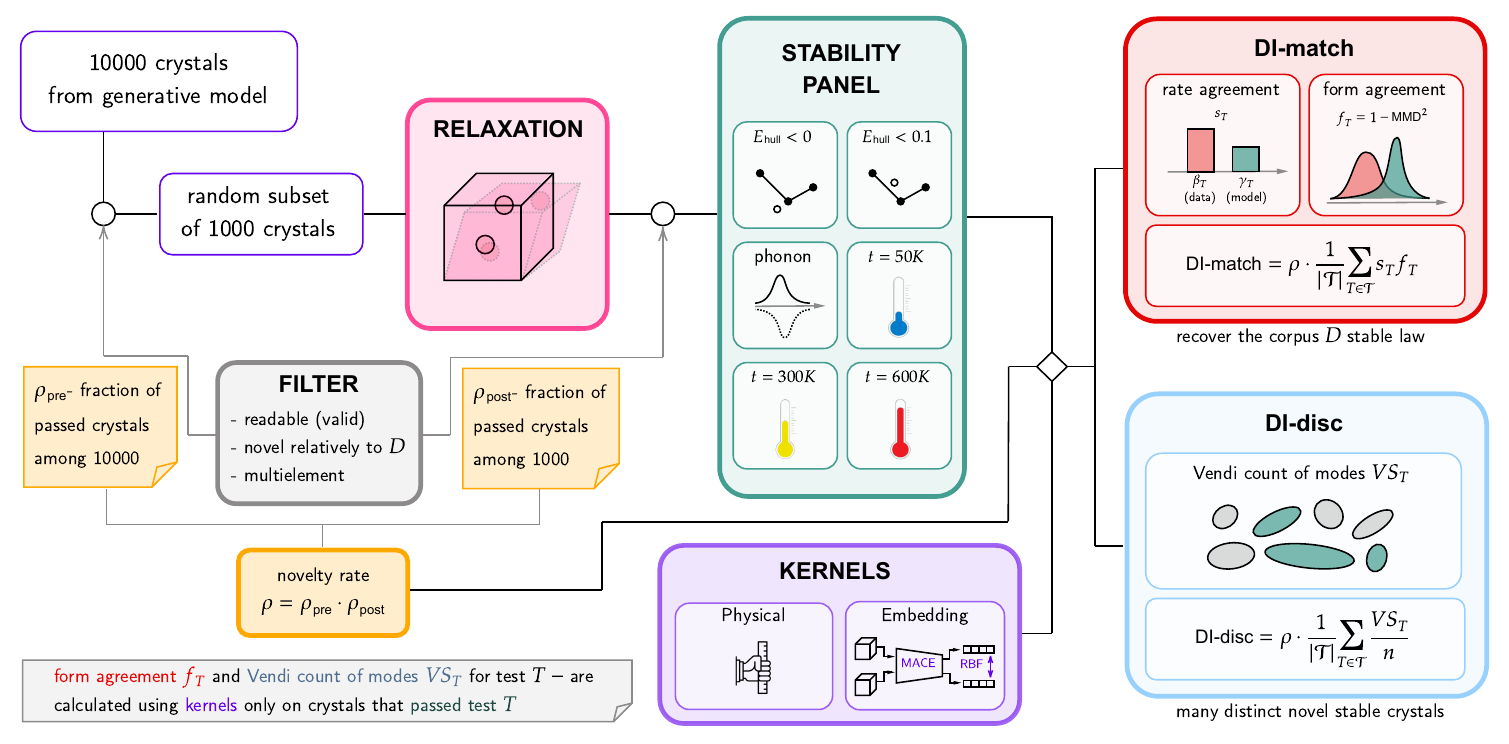}
\caption{DISTINCTA pipeline on one generator dump.
From $N{=}10{,}000$ emitted crystals, a novelty filter (readable, multielement, unmatched to $D$) and an evaluated subset of size up to $n{=}1000$ yield the novelty rate $\rho=\rho_{\mathrm{pre}}\cdot\rho_{\mathrm{post}}$ after shared MLIP prerelaxation.
The shared stability panel then forms per-probe accepted sets; physical and Embedding kernels score those sets under two combination rules that are averaged only in terms of Rank: $\ScoreMatch$ (rate agreement $s_T$ times form agreement $f_T$) recovers the corpus stable law, while $\ScoreDisc$ (Vendi mode count $\mathrm{VS}_T/n$) rewards many distinct novel stable crystals.}
\label{fig:gembench-scheme}
\end{figure}

DISTINCTA turns each generator dump into two numbers, never averaged into one leaderboard:
\begin{enumerate}
    \item \textbf{Stability filter.} Every crystal is checked with the same physical probes (phonons, short molecular dynamics at several temperatures, and energy above the Materials Project hull). Crystals that fail a probe are excluded from that probe's accepted set.
    \item \textbf{Novelty.} Copies of the training corpus $D$ are down-weighted by a novelty rate $\rho$ (identity match against $D$, including after a shared relaxation). Invalid outputs count against $\rho$ as well.
    \item \textbf{Matching score $\ScoreMatch$.} Among novel crystals that pass each probe: does the generator recover about the same pass fraction as the corpus, and do those stables \emph{look like} the corpus stables under a crystal similarity comparison? Both must hold; either failure zeros that probe's term.
    \item \textbf{Discovery score $\ScoreDisc$.} Among the same accepted crystals: how many \emph{distinct} stable modes does the generator find per evaluated sample? Discovery rewards as many distinct novel stables as possible; near-duplicates of one motif count as little diversity.
\end{enumerate}
Both scores use the same probes, the same novelty reference $D$, and the same pair of similarity comparisons (reported as separate columns). A ranking disagreement between matching and discovery is therefore about the aim, not about changing the instruments.
In short, the aims agree on what stability is, but disagree on pass fractions and on the desired shape of crystals that pass the checks.
Figure~\ref{fig:gembench-scheme} summarizes this shared pipeline; the sections below fill in the probes, the crystal-similarity kernels, and the exact formulae, and the rest of this subsection only names the shared objects those formulae reuse.

\paragraph{Shared objects (notation).}
Fix a finite panel $\mathcal{T}$ of probes; each $T\in\mathcal{T}$ is a yes/no test on one crystal.
Write $V=1$ if the crystal is readable and multi-element, $N_D=1$ if it is novel versus $D$, and $S_T=1$ if it passes $T$.
Novelty is identity matching against $D$; uniqueness is computed only for diagnostics.
The generator emits a pool of size $N$; both scores use an evaluated subset of size $n$ drawn from crystals with $V=N_D=1$ after the post-relaxation novelty filter (Section~\mbox{\ref{sec:eval-protocol}}).
The \emph{accepted} set at $T$ is those evaluated crystals with $S_T=1$; write $m_T$ for its size (the sample on which rates and similarity kernels act).
The novelty rate is $\rho=\rho_{\mathrm{pre}}\cdot\rho_{\mathrm{post}}$: the emitted fraction with $V=N_D=1$, times the fraction of the proposed subset that remains unmatched to $D$ after shared machine-learning interatomic potential (MLIP) prerelaxation.
Per-probe rate agreement $s_T$, form agreement $f_T$, and Vendi mode count $\mathrm{VS}_T$ are defined with the scores below.
The two scores differ only in how they read that sample (rate$+$form versus mode count per attempt) and are reported separately.

\subsection{Object-level quality: the stability panel}
\label{sec:object-level}

Each probe asks whether one crystal is a plausible material under one physical check.
Accepted sets for the scores are exactly the crystals that pass that check (and the novelty filter from above).
All six probes run after a shared cell relaxation with a frozen universal MLIP, so generated and corpus crystals are compared at a local minimum of the same potential.
A static clash screen on the raw and relaxed geometry gates the panel: a failed crystal skips the remaining tests, so dynamics cannot anneal overlapping atoms into a pass.
The tests are:
\begin{itemize}
    \item \textbf{Phonon.} No modes below $-10^{-3}$~THz on the Brillouin-zone mesh of the relaxed crystal.
    \item \textbf{MD at $50$, $300$, $600$~K.} An NPT trajectory survives. Hard integrity (non-finite state, internuclear clash below $0.50$~\AA, volume or energy runaway) fails at every temperature; soft melt votes (liquid-like $g(r)$, diffusivity, volume drift) run after an equilibration grace at $300$~K and $600$~K only. Failure at a lower temperature stops the ladder.
    \item \textbf{Energy above hull.} Relaxed MLIP energy per atom above a frozen DFT Materials Project hull~\mbox{\citep{jain2013commentary}}, at $0$~eV/atom (on-hull) and $0.1$~eV/atom (metastable).
\end{itemize}
The default probes are
\begin{equation}
\label{eq:panel}
\{\text{Phonon},\;
\text{Stable}_{50},\;
\text{Stable}_{300},\;
\text{Stable}_{600},\;
\text{EaH}_{0},\;
\text{EaH}_{0.1}\}.
\end{equation}
Each probe is a distinct quality class (dynamical stability, survival at a given temperature, on-hull or metastable membership).
The benchmark does not prioritize one class over another, so both scores use an unweighted mean over $\mathcal{T}$: a model that is strong on hull alone cannot dominate the mean.
Full pass/fail thresholds, nesting of the MD and hull cuts, the corpus-rate floor that admits a probe into $\mathcal{T}$, the MD speedup retune, and catalog validation live in Appendix~\ref{sup:stability-tuning}.

\subsection{Set-level quality: kernels}
\label{sec:kernels}

Stability probes score one crystal at a time.
They cannot tell whether two accepted sets follow the same distribution, or whether a set has collapsed onto a few motifs.
For those questions we use a positive-definite similarity kernel $\kappa$ on crystals.

Before trusting any kernel as a score term, we calibrate it against a frozen suite of controlled mode collapses: mixtures that concentrate a reference pool onto extreme cores along nine named margins (atom count, element count, crystal system, density, cell anisotropy, minimum internuclear distance, packing fraction, cell metric, and composition statistics), plus null probes that must read as similar.
A kernel that cannot detect these collapses is not used alone.
Suite construction, estimators, and fitted parameters live in Appendix~\ref{sup:kernel-calibration}; when models are compared, the fit pool is the training corpus of that comparison block (Section~\ref{sec:cohorts}).

\paragraph{Embedding kernel.}
A frozen MACE-MP network~\mbox{\citep{batatia2022mace}} maps each crystal to the mean of its final-layer node features.
After pool standardization,
\begin{equation}
\label{eq:mace-kernel}
\kappa_{\mathrm{embed}}(x,x')
=
w\,\exp\bigl(-\|z(x)-z(x')\|^2/(2\ell^2)\bigr),
\end{equation}
with lengthscale $\ell$ fixed at the pool median heuristic and scale $w$ fit by bagged $\pi^2$ least squares (Appendix~\ref{sup:kernel-calibration}).
Even after scaling $w$, this kernel tracks continuous geometry only weakly and misses several discrete and composition collapses, so we accompany it with a hand-crafted physical kernel.

\paragraph{Physical kernel.}
Each crystal is encoded by size, symmetry, packing, cell-geometry, and composition channels; each channel is a Gaussian on a pool-standardized encoding, and
\begin{equation}
\label{eq:physical-kernel}
\kappa_{\mathrm{phys}}(x,x')
=
\sum_{j} w_j\kappa_j(x,x'),
\qquad
w_j\ge 0.
\end{equation}

Form agreement in matching and mode counting in discovery both use the same $\kappa$, so the kernel is a shared similarity prior rather than a per-aim gadget.
The two kernels are reported as separate score columns; ranking tables also give a Rank column that is the mean of the two per-kernel competition ranks (Section~\ref{sec:rankings}).

\subsection{The matching score ($\ScoreMatch$)}
\label{sec:dataset-score}

The matching score asks whether the generator recovers the corpus pass fraction and whether those stables look like the corpus, with a penalty for copying $D$.
The reference $D$ is the target dataset (currently MP-20 train; the training-data block may change $D$, Section~\ref{sec:cohorts}).
Write
\begin{equation}
\label{eq:dataset-rates}
\rho
=
\rho_{\mathrm{pre}}\cdot\rho_{\mathrm{post}},
\qquad
\gamma_T
=
\Pr_G(S_T=1\mid V=N_D=1),
\qquad
\beta_T
=
\Pr_D(S_T=1),
\end{equation}
where $\rho$ is the novelty rate (invalid outputs and copies of $D$ count against it, including matches that appear only after shared MLIP prerelaxation; Appendix~\ref{sup:reproducibility}, Table~\ref{tab:rho-postrelax}), $\gamma_T$ is the generator pass rate on the evaluated novel subset, and $\beta_T$ is the corpus pass rate.
Rate agreement is
\begin{equation}
\label{eq:rate-agreement}
s_T
=
\mathrm{clip}\!\left(1-\frac{|\beta_T-\gamma_T|}{\beta_T},0,1\right),
\end{equation}
so $s_T=1$ exactly when $\gamma_T=\beta_T$; both under-stability and over-stability are punished.

Form agreement uses the kernel maximum mean discrepancy ($\MMD$) of Gretton et al.~\mbox{\citep{gretton2012kernel}}: a two-sample distance that is zero when the two laws agree under $\kappa$ and grows as they separate.
For laws $P$ and $Q$ on crystals,
\begin{equation}
\label{eq:mmd}
\MMD^2_{\kappa}(P,Q)
=
\mathbb{E}_{x,x'\sim P}[\kappa(x,x')]
+
\mathbb{E}_{y,y'\sim Q}[\kappa(y,y')]
-
2\,\mathbb{E}_{x\sim P,\,y\sim Q}[\kappa(x,y)].
\end{equation}
For each probe $T$, under whichever of $\kappa_{\mathrm{embed}}$ or $\kappa_{\mathrm{phys}}$ is being scored, the bounded form term is
\begin{equation}
\label{eq:form}
f_T
=
1-\mathrm{clip}\bigl(\MMD^2_{\kappa}(P_T,Q_T),0,1\bigr),
\end{equation}
where $P_T$ is the empirical law of generated crystals with $V=N_D=S_T=1$, $Q_T$ is the empirical law of corpus crystals with $S_T=1$, and $f_T=0$ for an empty accepted set.
Because each kernel was calibrated to catch the mode collapses in Section~\ref{sec:kernels}, a collapse or shift of the accepted set is punished at a severity fixed before any generator was scored.
\begin{equation}
\label{eq:score-d}
\boxed{
\ScoreMatch
=
\rho\cdot
\frac{1}{|\mathcal{T}|}
\sum_{T\in\mathcal{T}}
s_T\,f_T.
}
\end{equation}
The product is the combination rule: rate and form must both match; a failure of either zeros the per-test term.
As a concrete contrast: a dump that matches the corpus pass rate $\beta_T$ but collapses onto one motif gets $s_T\approx 1$ and $f_T\approx 0$, so the term is zero; a dump whose accepted set looks like the corpus but with $\gamma_T\ll\beta_T$ is limited by $s_T$.
Keeping rate and form separate makes that trade-off explicit (a single MMD on unequal set sizes would bake one in).
Crystal generators can copy structures from $D$, and identity matchers detect those copies, so DISTINCTA multiplies matching by $\rho$ as an anti-overfitting factor: $\rho=0$ scores $0$.

\subsection{The discovery score ($\ScoreDisc$)}
\label{sec:foundation-score}

The discovery score asks how many distinct novel stables the generator captures per attempt (as many distinct modes as possible), with copies of $D$ excluded throughout.
Distinctness is measured by the Vendi score~\mbox{\citep{friedman2023vendi}}: if $\lambda$ are the eigenvalues of the kernel Gram $K/m$ on an accepted sample of size $m$, the effective species count is
\begin{equation}
\label{eq:vendi}
\mathrm{VS}
=
\exp\Bigl(-\sum_{i}\lambda_i\log\lambda_i\Bigr).
\end{equation}
The Gram uses the same kernel as matching ($\kappa_{\mathrm{embed}}$ or $\kappa_{\mathrm{phys}}$), diagonally normalized; for $\kappa_{\mathrm{phys}}$ it is sharpened so that a typical crystal separates from most of a reference pool (frozen before any generator is scored; Appendix~\ref{sup:foundation-sigma}).
A Dirac mass gives $\mathrm{VS}=1$; fully dissimilar crystals give $\mathrm{VS}=m$; families of near-duplicates sit in between.
For each test $T$, write $\mathrm{VS}_T$ for that count on the accepted set at $T$ (novel versus $D$ and $S_T=1$), or $0$ if the set is empty, and let $n$ be the evaluated-subset size (Section~\ref{sec:eval-protocol}).
Then
\begin{equation}
\label{eq:score-f}
\boxed{
\ScoreDisc
=
\rho\cdot
\frac{1}{|\mathcal{T}|}
\sum_{T\in\mathcal{T}}
\frac{\mathrm{VS}_T}{n},
}
\end{equation}
with the same $\rho$ as in $\ScoreMatch$.
Accepted sets are already novel, so $\mathrm{VS}_T/n$ is modes per evaluated attempt; multiplying by $\rho$ charges invalids and copies of $D$ and yields a per-generated-sample reading.
$\ScoreDisc$ is a fixed-budget statistic: compare generators only at the same $N$, $n$, kernel calibration, and stability protocol.
A model that finds $100$ crystals from $10$ modes outranks one that finds $1000$ from $2$; extra copies of families already in the Gram stop raising $\mathrm{VS}$; an empty accepted set scores $0$, and a fully collapsed one scores $\rho/n$.

\section{Related work}
\label{sec:related-work}

\paragraph{Distribution matching.}
Classical evaluation measures reference agreement under a feature map: FID, Inception Score, kernel MMD, and precision--recall~\citep{heusel2017gans,salimans2016improved,gretton2012kernel,sajjadi2018assessing,kynkaanniemi2019improved}.
CDVAE set the crystal template still used by most models~\citep{xiecrystal}: validity, test-set coverage, and Earth-mover distances on density, energy, and element count; LeMat-GenBench keeps Jensen--Shannon, MMD, and Fr\'echet distances on compositions, densities, and MLIP embeddings~\citep{betala2025lemat}.
These answer matching but are a poor discovery reading~\citep{de2025generative}, and are usually computed on the full dump so failures and copies enter with plausible novel crystals.
Composition-conditioned CSP reconstruction (METRe, cRMSE)~\citep{martirossyan2025glitter} is out of scope (Section~\ref{sec:introduction}).

\paragraph{Discovery and novelty.}
MatterGen made S.U.N.\ the default discovery headline~\citep{zeni2025generative}; later models report the same product or close variants~\citep{kazeevwyckoff,betala2025lemat}.
S.U.N.\ is a yield: silent on corpus match, with uniqueness equated with diversity.
Continuous variants fold uniqueness, novelty, and stability into one tunable scalar~\citep{negishi2026continuous}, so a gain in yield can hide collapse.
Identity matching with \texttt{StructureMatcher}~\citep{ong2013python} is a discrete predicate: two unique crystals can occupy one motif, and uniqueness falls with batch size~\citep{de2025generative}.
A discovery score therefore needs a continuous notion of distinctness on the accepted set, not only a unique-count.

\paragraph{Object-level stability.}
S.U.N.\ stability is almost always energy above a hull after MLIP or DFT relaxation~\citep{zeni2025generative,betala2025lemat}, yet a crystal on the hull can still have imaginary phonons~\citep{de2025generative,han2025phononbench}, and PhononBench finds dynamical-stability rates far below hull-based S.U.N.~\citep{han2025phononbench}.
Universal MLIPs make phonons and short MD cheap~\citep{deng2023chgnet,batatia2022mace,loew2025universal}, yet most leaderboards keep a single hull bit; Matbench Discovery ranks MLIPs on hull classification of pre-existing candidates~\citep{riebesell2025matbench}, a different object from generators.

\paragraph{Benchmarks without the split.}
LeMat-GenBench already juxtaposes matching-style distances and discovery-style yields~\citep{betala2025lemat}, but as parallel indicators without aim-specific combination rules or rankings.
PhononBench~\citep{han2025phononbench}, cSUN~\citep{negishi2026continuous}, and energy-filtered search~\citep{merchant2023scaling} supply pieces side by side or in one scalar.
DISTINCTA scores matching and discovery separately under a shared panel and shared set-level kernels (Section~\ref{sec:benchmark}): accepted sets are filtered before set-level comparison, and the two aims never collapse into one scalar.
Section~\ref{sec:experiments} shows that this separation changes how public checkpoints rank relative to each other and to S.U.N.
Architectures surveyed by De~Breuck et al.~\citep{de2025generative} span the generators we score.

\section{Experiments}
\label{sec:experiments}

Section~\ref{sec:rankings} ranks public checkpoints under both scores, Section~\ref{sec:sun-reorder} compares those rankings to S.U.N., and Section~\ref{sec:variability} checks that the evaluation budget resolves the reported differences.
Models are scored as published (none were tuned on DISTINCTA), not as aim-specific paradigm ceilings.

\subsection{Evaluation protocol}
\label{sec:eval-protocol}

Every model uses the same panel, kernels, and combination rules (Section~\ref{sec:benchmark}).
The generator emits $N=10{,}000$ crystals; stability and kernels run on up to $n=1000$ novel-eligible crystals (readable, multi-element, unmatched to $D$), after dropping any that match $D$ only after shared prerelaxation (Appendix~\ref{sup:reproducibility}).
The same dump feeds both scores; only the combination rule changes.
Both scores are reported under the physical kernel and the Embedding kernel as separate columns (Section~\ref{sec:kernels}).

\subsection{Training-data blocks}
\label{sec:cohorts}

A checkpoint must be scored against a reference that covers what it was trained on: a model trained on a superset of MP-20 can look novel versus MP-20 while copying its own training set.
We therefore split evaluation by training support and rank within each block only: ranks are never compared across blocks, because $D$ and the fitted kernels differ.
Within each block the kernels are fitted on that block's training corpus (Appendix~\ref{sup:kernel-calibration}).
All samples come from public repositories at pinned checkpoints.

\paragraph{Block 1: MP-20.}
Eligible checkpoints require no training data beyond MP-20~\citep{xiecrystal}: Crystalite~\citep{hadziveljkovic2026crystalite}, DiffCSP++~\citep{jiaospace}, MiAD~\citep{okhotin2025miad}, MatterGen~\citep{zeni2025generative}, DiffCSP~\citep{jiao2023crystal}, FlowMM~\citep{miller2024flowmm}, CrystalDiT~\citep{yi2026crystaldit}, Wyformer-DiffCSP++~\citep{kazeevwyckoff,jiaospace}, SymmCD~\citep{levysymmcd}, and OMatG~\citep{hoellmer2025omatg}.
Novelty, matching corpus $D$, and kernel-fit pool are MP-20 train.

\paragraph{Block 2: Alex-MP-20.}
MatterGen and MiAD trained on Alex-MP-20~\citep{zeni2025generative}: novelty, $D$, and kernel fit use Alex-MP-20 rather than Block~1 packs.

\subsection{Rankings}
\label{sec:rankings}

Tables~\ref{tab:dataset-ranking} and~\ref{tab:foundation-ranking} report the two rankings, split by block.
High $\ScoreMatch$ means the dump recovers corpus stable rates and shapes under the chosen similarity comparison; high $\ScoreDisc$ means many distinct novel stables per attempt. Do not average the two scores.
Each kernel is ranked on its own: models are sorted by that kernel's score and assigned competition ranks, tying a model to the current leader when it lies within a shared resolution scale $t=2\hat\sigma$ of the leader (Section~\ref{sec:variability}).
The Rank column is the mean of the two kernel ranks (a convenience for one row order, not a fusion of aims); rows are ordered by it, with the physical score as tie-break.
Under the MP-20 and Alex-MP-20 headers, the $D$ row scores dataset $D$ as a generator with every crystal treated as novel ($\rho=1$); it is not ranked.
\begin{table}[ht]
\caption{Matching ranking ($N=10{,}000$, evaluated size up to $n=1000$ after the post-relax novelty filter), with $\rho=\rho_{\mathrm{pre}}\cdot\rho_{\mathrm{post}}$ (Table~\ref{tab:rho-postrelax}).
The $D$ row scores dataset $D$ as a generator with $\rho=1$ (not ranked). Ties use $t=0.058$ (physical) and $t=0.047$ (Embedding).}
\label{tab:dataset-ranking}
\centering
\begin{small}
\setlength{\tabcolsep}{4pt}
\begin{tabular*}{0.8\linewidth}{@{}l@{\extracolsep{\fill}}ccc@{}}
\toprule
Model & Physical & Embedding & Rank \\
\midrule
\multicolumn{4}{@{}l}{\itshape MP-20 ($D=$ MP-20 train)} \\
\midrule
$D$ & $1.000$ & $1.000$ & --- \\
MiAD & $0.524$ & $\mathbf{0.632}$ & $\mathbf{1.5}$ \\
DiffCSP++ & $0.519$ & $\mathbf{0.669}$ & $\mathbf{1.5}$ \\
Crystalite & $\mathbf{0.618}$ & $0.477$ & $2.0$ \\
Wyformer-DiffCSP++ & $0.498$ & $0.550$ & $2.0$ \\
SymmCD & $0.376$ & $0.580$ & $2.5$ \\
MatterGen & $0.469$ & $0.195$ & $3.0$ \\
FlowMM & $0.478$ & $0.111$ & $3.5$ \\
DiffCSP & $0.419$ & $0.217$ & $3.5$ \\
CrystalDiT & $0.211$ & $0.487$ & $3.5$ \\
OMatG & $0.365$ & $0.033$ & $4.5$ \\
\midrule
\multicolumn{4}{@{}l}{\itshape Alex-MP-20 ($D=$ Alex-MP-20)} \\
\midrule
$D$ & $1.000$ & $1.000$ & --- \\
MiAD & $\mathbf{0.490}$ & $\mathbf{0.545}$ & $\mathbf{1.0}$ \\
MatterGen & $\mathbf{0.485}$ & $0.397$ & $1.5$ \\
\bottomrule
\end{tabular*}
\end{small}
\end{table}

\begin{table}[ht]
\caption{Discovery ranking with the same $\rho=\rho_{\mathrm{pre}}\cdot\rho_{\mathrm{post}}$; $\ScoreDisc=\rho\cdot\mathrm{mean}_T(\mathrm{VS}_T/n)$ on the post-filter eval subset (size up to $n=1000$).
The $D$ row scores dataset $D$ as a generator with $\rho=1$ (not ranked). Ties: $t=0.004$ (physical) and $t=0.008$ (Embedding).}
\label{tab:foundation-ranking}
\centering
\begin{small}
\setlength{\tabcolsep}{4pt}
\begin{tabular*}{0.8\linewidth}{@{}l@{\extracolsep{\fill}}ccc@{}}
\toprule
Model & Physical & Embedding & Rank \\
\midrule
\multicolumn{4}{@{}l}{\itshape MP-20 ($D=$ MP-20 train)} \\
\midrule
$D$ & $0.103$ & $0.012$ & --- \\
DiffCSP & $0.107$ & $0.051$ & $\mathbf{2.0}$ \\
MatterGen & $0.106$ & $0.053$ & $\mathbf{2.0}$ \\
DiffCSP++ & $\mathbf{0.121}$ & $0.015$ & $2.5$ \\
FlowMM & $0.087$ & $\mathbf{0.095}$ & $2.5$ \\
SymmCD & $0.107$ & $0.015$ & $3.0$ \\
OMatG & $0.082$ & $\mathbf{0.091}$ & $3.0$ \\
Wyformer-DiffCSP++ & $0.099$ & $0.016$ & $3.5$ \\
Crystalite & $0.091$ & $0.030$ & $3.5$ \\
CrystalDiT & $0.077$ & $0.016$ & $5.0$ \\
MiAD & $0.065$ & $0.016$ & $5.5$ \\
\midrule
\multicolumn{4}{@{}l}{\itshape Alex-MP-20 ($D=$ Alex-MP-20)} \\
\midrule
$D$ & $0.100$ & $0.011$ & --- \\
MatterGen & $\mathbf{0.095}$ & $\mathbf{0.020}$ & $\mathbf{1.0}$ \\
MiAD & $0.074$ & $\mathbf{0.012}$ & $1.5$ \\
\bottomrule
\end{tabular*}
\end{small}
\end{table}

\begin{figure}[t]
\centering
\includegraphics[width=\textwidth]{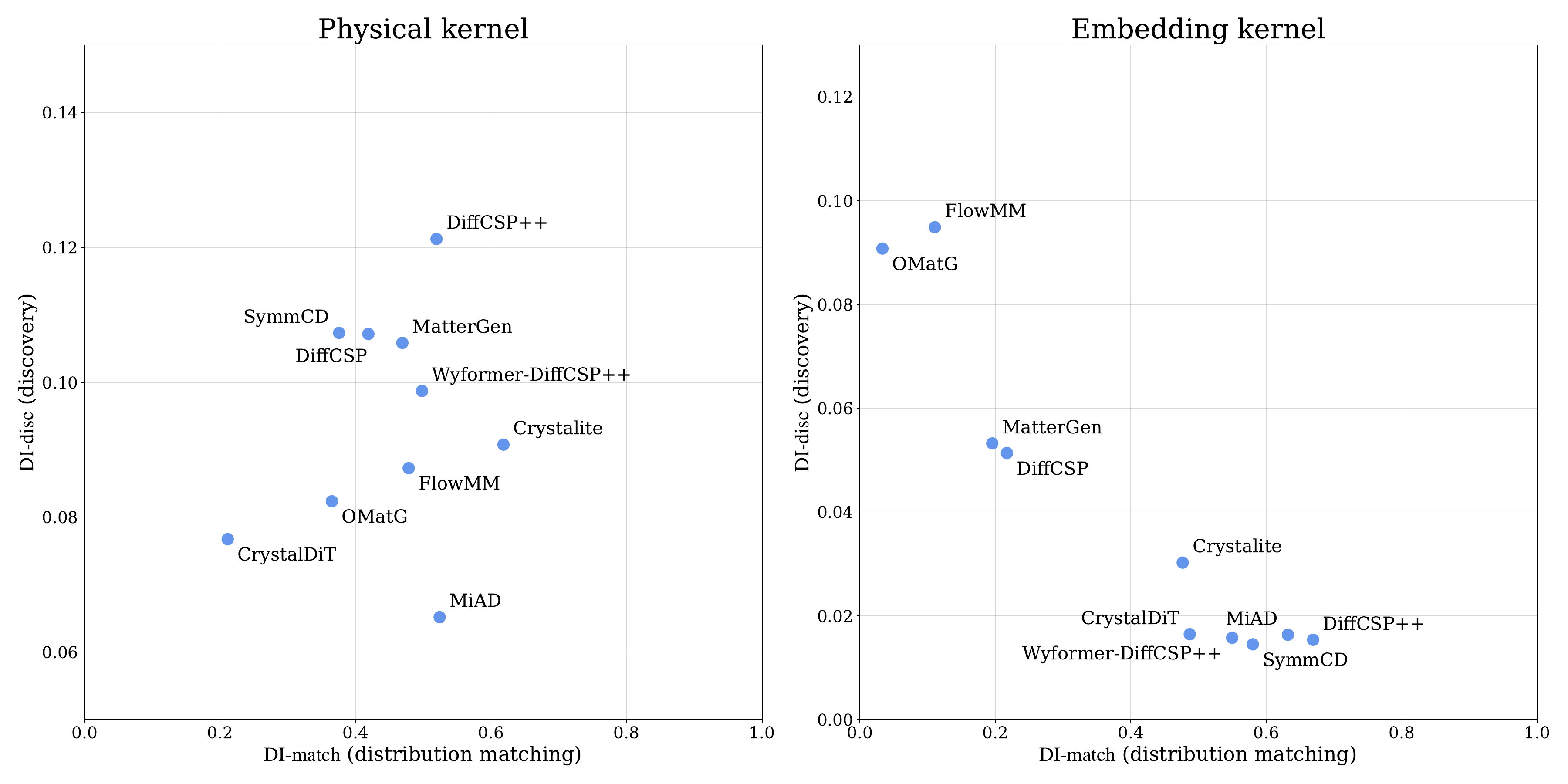}
\caption{$\ScoreMatch$ versus $\ScoreDisc$ for the ten MP-20 checkpoints under the physical kernel (left) and the Embedding kernel (right), $N=10{,}000$ and evaluated size up to $n=1000$ after the post-relaxation novelty filter.
The two scores induce different orderings under either kernel, and the kernels themselves disagree most on the discovery axis.}
\label{fig:score-scatter}
\end{figure}

Figure~\ref{fig:score-scatter} shows weak correlation on the MP-20 block: matching leaders are not discovery leaders under either similarity comparison.
Points near the top-right would be strong at both aims; the observed cloud is not.
Choose by the aim the generator is meant to serve and by how crystal similarity is defined.

The leaders make the split concrete.
MiAD and DiffCSP++ share the best matching Rank ($1.5$), while Crystalite leads the physical matching column but sits at Rank~$2.0$ overall and mid-table on discovery (Rank~$3.5$).
DiffCSP and MatterGen share the best discovery Rank ($2.0$); FlowMM leads the Embedding discovery column while DiffCSP++ leads the physical one.
MiAD shares that matching Rank~$1.5$ yet finishes last on discovery (Rank~$5.5$): corpus agreement can coexist with a narrow novel cover.
The kernels disagree most on discovery, so both kernel columns and the mean Rank matter.
CrystalDiT is a useful negative for physical matching: lowest $\ScoreMatch$ in the block ($\rho{=}0.615$ after post-relaxation novelty loss), because its on-hull accepted set disagrees sharply with the corpus, even though its Embedding matching score is mid-table.
Appendix~\ref{sup:per-test-diagnostics} shows where high panel yield is lost to form disagreement or to low Vendi; a strong yield need not survive into either DISTINCTA mean.
On Alex-MP-20 the physical matching scores tie under $t$ while MiAD leads the Embedding column; MatterGen leads discovery.
With only two models the block checks protocol transfer rather than a broad ranking.

\subsection{Relation to S.U.N.}
\label{sec:sun-reorder}

Table~\ref{tab:sun-chgnet} reports CHGNet S.U.N.\ and M.S.U.N.\ on the same ten MP-20 dumps under the published protocol~\citep{zeni2025generative} (CHGNet hull; DISTINCTA uses MACE-small).
S.U.N.\ uses $E_{\mathrm{hull}}<0$; M.S.U.N.\ uses $0.1$~eV/atom.
Same-dump MACE novel-stable yields at the on-hull cut (Appendix~\ref{sup:per-test-diagnostics}, Table~\ref{tab:stable-fraction-rho}, $\mathrm{EaH}_{0}$) keep the same top three as CHGNet S.U.N.\ (MiAD, CrystalDiT, Crystalite), so the $\ScoreDisc$ reorder is not only an MLIP swap.
\begin{table}[ht]
\caption{CHGNet S.U.N.\ and M.S.U.N.\ on the same ten generation dumps as the MP-20 rankings ($10{,}000$ crystals, novelty versus MP-20).
The standard CHGNet S.U.N.\ protocol is kept as a representative of published S.U.N.\ leaderboards; the DISTINCTA panel uses MACE-small.
S.U.N.\ uses $E_{\mathrm{hull}}<0$; M.S.U.N.\ uses $E_{\mathrm{hull}}<0.1$~eV/atom.
The last two columns copy the Rank values from the MP-20 block of Tables~\ref{tab:dataset-ranking} and~\ref{tab:foundation-ranking} (post-relaxation $\rho$).}
\label{tab:sun-chgnet}
\centering
\begin{small}
\setlength{\tabcolsep}{4pt}
\begin{tabular*}{0.8\linewidth}{@{}l@{\extracolsep{\fill}}cccc@{}}
\toprule
Model & S.U.N.\ (\%) & M.S.U.N.\ (\%) & $\ScoreMatch$ rank & $\ScoreDisc$ rank \\
\midrule
MiAD & $\mathbf{13.2}$ & $55.9$ & $\mathbf{1.5}$ & $5.5$ \\
Crystalite & $11.0$ & $54.3$ & $2.0$ & $3.5$ \\
CrystalDiT & $12.3$ & $44.5$ & $3.5$ & $5.0$ \\
MatterGen & $8.3$ & $\mathbf{56.0}$ & $3.0$ & $\mathbf{2.0}$ \\
DiffCSP++ & $9.0$ & $43.2$ & $\mathbf{1.5}$ & $2.5$ \\
DiffCSP & $8.6$ & $48.5$ & $3.5$ & $\mathbf{2.0}$ \\
SymmCD & $9.0$ & $39.1$ & $2.5$ & $3.0$ \\
FlowMM & $6.8$ & $40.4$ & $3.5$ & $2.5$ \\
Wyformer-DiffCSP++ & $7.9$ & $37.9$ & $2.0$ & $3.5$ \\
OMatG & $4.0$ & $38.9$ & $4.5$ & $3.0$ \\
\bottomrule
\end{tabular*}
\end{small}
\end{table}

The orderings differ: MiAD leads S.U.N.\ and sits last on $\ScoreDisc$; CrystalDiT is second on S.U.N.\ and near the bottom on DISTINCTA discovery; DiffCSP shares the top $\ScoreDisc$ Rank with MatterGen.
High S.U.N.\ can reflect near-duplicates past a hull cut, while $\ScoreDisc$ rewards distinct modes and $\ScoreMatch$ rewards corpus agreement.
Read S.U.N.\ as a hull-yield reference, not as a stand-in for either DISTINCTA aim.
Appendix~\ref{sup:eah-only-scores} recomputes both scores with only the two hull cuts: matching leaders stay near the top, but discovery compresses into a multi-model tie that still excludes the S.U.N.\ leader.

\subsection{Sampling variability}
\label{sec:variability}

Rankings are informative only where score differences exceed resolution $t=2\hat\sigma$ (Section~\ref{sec:rankings}).
Table~\ref{tab:variability} compares MatterGen mean$\pm$std and top-five adjacent gaps at a smaller protocol ($N{=}1000$, $n{=}100$) and the proposed one ($N{=}10{,}000$, $n{=}1000$).
At the smaller size, physical $\ScoreMatch$ noise exceeds the leading gap (other columns already separate), so that column would collapse into one tie class: neighbour gaps that look decisive at $N{=}10{,}000$ are unresolved at $N{=}1000$.
At the proposed size, $t$ lies at or below the top-five gaps in every column; $N{=}10{,}000$, $n{=}1000$ is the scale that resolves the reported differences.
$\ScoreDisc$ is incomparable across budgets, and $t$ is a shared scale transferred from one generator, not a per-model standard error (Appendix~\ref{sup:reproducibility}).
\begin{table}[H]
\caption{Sampling variability at two evaluation sizes ($D=$ MP-20 train; smaller $N{=}1000$, $n{=}100$ vs proposed $N{=}10{,}000$, $n{=}1000$).
MatterGen: mean$\pm$std; gap: mean adjacent difference among the MP-20 top five (Tables~\ref{tab:dataset-ranking}--\ref{tab:foundation-ranking}) vs $t=2\hat\sigma$.
Benchmark time on 1 A100; $\ScoreDisc$ incomparable across $n$ (Appendix~\ref{sup:reproducibility}).}
\label{tab:variability}
\centering
\begin{small}
\setlength{\tabcolsep}{4pt}
\begin{tabular*}{\textwidth}{@{}l@{\extracolsep{\fill}}ccccc@{}}
\toprule
Setup & Benchmark time & \multicolumn{2}{c}{$\ScoreMatch$} & \multicolumn{2}{c}{$\ScoreDisc$} \\
\cmidrule(lr){3-4} \cmidrule(lr){5-6}
 & (h, 1 A100) & Physical & Embedding & Physical & Embedding \\
\midrule
\multicolumn{6}{@{}l}{\itshape Smaller subsets ($N{=}1000$, $n{=}100$)} \\
\midrule
MatterGen & ${\approx}6$\,h & $0.426{\pm}0.140$ & $0.163{\pm}0.105$ & $0.367{\pm}0.008$ & $0.191{\pm}0.016$ \\
Top-5 mean adjacent gap & & $0.033$ & $0.265$ & $0.016$ & $0.124$ \\
\midrule
\multicolumn{6}{@{}l}{\itshape Proposed protocol ($N{=}10{,}000$, $n{=}1000$)} \\
\midrule
MatterGen & ${\approx}60$\,h & $0.462{\pm}0.029$ & $0.177{\pm}0.023$ & $0.108{\pm}0.002$ & $0.057{\pm}0.004$ \\
Top-5 mean adjacent gap & & $0.087$ & $0.083$ & $0.018$ & $0.050$ \\
\bottomrule
\end{tabular*}
\end{small}
\end{table}

\section{Conclusion}
\label{sec:conclusion}

DISTINCTA scores matching and discovery separately under a shared stability panel and kernels, so ranking disagreements reflect the aim rather than the instruments.
On MP-20, MiAD and DiffCSP++ share the best matching Rank while DiffCSP and MatterGen share the best discovery Rank, and MiAD (the CHGNet S.U.N.\ leader) finishes last on $\ScoreDisc$; kernel columns disagree most on discovery, with the $N{=}10{,}000$, $n{=}1000$ budget resolving the reported differences under the transferred $t$.
The tables report published checkpoints, not capacity after DISTINCTA-aware selection: offer aim-specialized variants and report $\ScoreMatch$ for corpus extraction and $\ScoreDisc$ for distinct novel stables, rather than averaging them into one leaderboard.

\subsection{Limitations}
\label{sec:limitations}

Stability is an MLIP screening proxy rather than experimental or DFT proof, and short NPT MD does not establish kinetic stability (Appendix~\ref{sup:md-screen}).
$\ScoreDisc$ is comparable only under matched $N$, $n$, kernels, and panel; reported uncertainty is evaluated-subset sampling with a transferred $t$, and the main evidence is the ten-model MP-20 block.

\section{Acknowledgements}\label{sec:acknowledgements}

The work of AO and ML was supported by the grant for research centers in the field of AI provided by the Ministry of Economic Development of the Russian Federation in accordance with the agreement 000000C313925P4E0002 and the agreement with HSE University No.~139-15-2025-009. This research was supported in part through computational resources of HPC facilities at NRU HSE.


\clearpage
\bibliography{literature}
\bibliographystyle{neurips_2026/icml_2026}


\newpage
\appendix
\section{Stability tests: tuning and validation}
\label{sup:stability-tuning}

Section~\ref{sec:object-level} names the six predicates and the clash gate.
This appendix states the full pass/fail logic and numeric thresholds used in DISTINCTA.
Implementation backends (integrators, batching, randomness) are omitted; every bound below is frozen in the benchmark protocol.

\subsection{Protocol overview}
\label{sup:stability-overview}

Each crystal is scored by six binary tests after a shared geometry preparation step.
A separate static \emph{clash gate} is not a member of the panel $\mathcal{T}$: a failed gate skips all remaining probes and zeros every flag, so dynamics cannot anneal overlapping atoms into a pass.

The default panel is
\begin{equation*}
\{\text{Phonon},\;
\text{Stable}_{50},\;
\text{Stable}_{300},\;
\text{Stable}_{600},\;
\text{EaH}_{0},\;
\text{EaH}_{0.1}\}.
\end{equation*}
Only probes with corpus pass fraction $\beta_T>0.05$ enter $\mathcal{T}$; otherwise rate and form comparisons are too noisy at the evaluation subset sizes used in the paper.
Each probe defines a distinct material-quality class; the benchmark does not prioritize one class over another, so both scores use an unweighted mean over $\mathcal{T}$.
The predicates are partly nested: the MD stages form a temperature ladder (failure at a lower temperature stops higher temperatures), and $\text{EaH}_{0.1}$ is implied by $\text{EaH}_{0}$.

All probes use the same frozen universal MLIP for forces and energies.
Crystals whose chemistry lies outside the MLIP element table fail every test.

\subsection{Shared relaxation and the clash gate}
\label{sup:clash-prerelax}

Every probe except phonon starts from a common \emph{prerelaxation}: the input cell is relaxed with a FIRE optimizer on the MLIP until the maximum atomic force falls below $0.05$~eV/\AA\ (cap $500$ steps), relaxing the cell volume and shape whenever the structure is a bulk 3D crystal.
Phonon stability applies an additional, tighter relaxation to $0.005$~eV/\AA\ before computing force constants.

Immediately after prerelaxation, a deterministic static clash screen runs on both the raw input and the relaxed geometry:
\begin{itemize}
    \item \textbf{Minimum internuclear distance} below $0.7$~\AA\ on the raw input or on the relaxed structure.
    \item \textbf{Maximum relaxed force} above $1.0$~eV/\AA.
\end{itemize}
Either condition fails the gate.
Non-finite positions, cell parameters, or volume after prerelaxation also fail the gate.
A gate failure assigns $S_T=0$ for every test and terminates the panel for that crystal.

\subsection{Phonon stability}
\label{sup:phonon}

Phonon stability asks whether the relaxed crystal has a real vibrational spectrum.
Force constants are computed by finite displacements ($0.01$~\AA) on a supercell of size $3\times3\times3$ for bulk crystals or $5\times5\times1$ for vacuum-padded 2D cells.
Frequencies are evaluated on a Brillouin-zone mesh of $30\times30\times30$ points (3D) or $50\times50\times1$ (2D).

The crystal \textbf{passes} if the minimum mesh frequency is at or above $-10^{-3}$~THz, equivalently, no mesh mode lies more than $10^{-3}$~THz below zero.
This threshold was not retuned on the known-solid catalogs in Section~\ref{sup:md-holdout}; it is the conventional imaginary-mode cutoff used throughout the benchmark.

\subsection{Energy above hull}
\label{sup:eah}

Thermodynamic stability is measured relative to a frozen DFT Materials Project convex hull~\citep{jain2013commentary}.
The MLIP relaxed energy per atom after the shared prerelaxation is compared to the hull energy of the same composition:
\begin{equation*}
\text{EaH} = E_{\mathrm{MLIP}}/N_{\mathrm{atoms}} - E_{\mathrm{hull}}^{\mathrm{DFT}}.
\end{equation*}
Two cuts define the official tests:
\begin{itemize}
    \item $\text{EaH}_{0}$: pass if $\text{EaH} < 0$~eV/atom (on or below the hull).
    \item $\text{EaH}_{0.1}$: pass if $\text{EaH} < 0.1$~eV/atom (metastable window).
\end{itemize}
Non-finite energies or missing hull entries fail both tests.
Hull thresholds were not retuned on the known-solid catalogs.

\subsection{Finite-temperature MD}
\label{sup:md-screen}

\subsubsection{Setup and ladder}

Each MD test runs constant-$NPT$ dynamics at approximately $1$~atm on an integer-replicated supercell sized to $60$--$128$ atoms.
The integration timestep is $1$~fs.
Trajectories are sampled every $1$~ps.
Three temperatures form a kinetic ladder ($50$, $300$, and $600$~K), and failure at a lower temperature stops the ladder; the screen is not a melting-point solver.

Per-temperature protocol lengths and equilibration grace periods (during which only hard integrity applies) are:
\begin{center}
\begin{small}
\setlength{\tabcolsep}{4pt}
\begin{tabular*}{0.72\linewidth}{@{}l@{\extracolsep{\fill}}cccc@{}}
\toprule
Temperature & Duration & Grace & Soft melt votes & $D_{\min}$ (Å$^2$/ps) \\
\midrule
$50$~K  & $6$~ps  & $2$~ps & off & --- \\
$300$~K & $12$~ps & $3$~ps & on  & $0.15$ \\
$600$~K & $20$~ps & $5$~ps & on  & $0.05$ \\
\bottomrule
\end{tabular*}
\end{small}
\end{center}
Here $D_{\min}$ is the diffusivity threshold used in the soft melt rule below.
At $300$~K the diffusivity cut is relaxed relative to the $600$~K default so that soft metals are not rejected by a single persistent diffusivity vote on sub-melting packings; true melts at $300$~K still exceed this bound.

\subsubsection{Hard integrity}

Hard integrity guards are active at every sample, including during the equilibration grace.
They detect numerical or packing collapse, not melting:
\begin{itemize}
    \item \textbf{Internuclear clash:} minimum interatomic distance below $0.50$~\AA\ at any sample (distinct from the static $0.7$~\AA\ gate).
    \item \textbf{Non-finite state:} non-finite atomic positions, cell, volume, or potential energy.
    \item \textbf{Catastrophic volume runaway:} relative volume change $|V-V_0|/V_0 > 5.0$ versus the reference cell at MD start, including during warmup when defined.
    \item \textbf{Post-equilibration volume explosion:} after the grace period, $|V-V_{\mathrm{warmup}}|/V_{\mathrm{warmup}} > 0.50$, where $V_{\mathrm{warmup}}$ is the mean cell volume over the grace window.
    \item \textbf{Energy excursion:} $|\Delta E|/N_{\mathrm{atoms}} > 5.0$~eV/atom relative to the initial MD energy.
\end{itemize}
Any hard failure ends the trajectory at that temperature and marks $\text{Stable}_T=0$.

At $50$~K only hard integrity is evaluated.
Soft melt votes at $50$~K were dropped because they reshuffled on marginal packings under resampling while the reproducible $50$~K failures were already caught by hard guards; the $50$~K stage is therefore an integrity screen, with kinetic melt verdicts deferred to $300$~K and $600$~K.

\subsubsection{Soft melt votes}

After the equilibration grace at $300$~K and $600$~K, three soft criteria vote for melting.
Each is evaluated on post-grace samples only:
\begin{enumerate}
    \item \textbf{Wendt--Abraham order parameter.} Let $d_{\mathrm{nn}}$ be the mean nearest-neighbor distance in the reference frame at MD start.
    In the radial shell from $0.7\,d_{\mathrm{nn}}$ to $1.4\,d_{\mathrm{nn}}$, compute $R = g(r_{\mathrm{first\,min}})/g(r_{\mathrm{first\,max}})$ on the instantaneous $g(r)$.
    A \textbf{vote fires} if $R > 0.50$ (liquid-like loss of long-range order).
    \item \textbf{Diffusivity.} Atomic displacements are accumulated with minimum-image conventions and corrected for homogeneous cell deformation under NPT.
    The mean-squared displacement $\mathrm{MSD}(t)$ is fit linearly for $t$ at or after the grace time; $D = \mathrm{slope}(\mathrm{MSD})/6$.
    A \textbf{vote fires} if $D > D_{\min}$, with $D_{\min}$ from the table above ($0.15$ at $300$~K, $0.05$ at $600$~K).
    \item \textbf{Volume drift.} Relative to the post-warmup reference volume $V_{\mathrm{warmup}}$, a \textbf{vote fires} if $|V-V_{\mathrm{warmup}}|/V_{\mathrm{warmup}} > 0.08$.
\end{enumerate}
The trajectory \textbf{fails} the soft melt rule if either condition holds:
\begin{itemize}
    \item at least \textbf{two} of the three criteria fire on the same $1$~ps sample, or
    \item \textbf{one} criterion fires on \textbf{three consecutive} $1$~ps samples (persistence over $\approx 3$~ps).
\end{itemize}
The default vote quorum is two simultaneous votes; the persistence rule catches slow melts that activate only one signal at a time.

For structures without a spanning covalent or ionic framework (molecular crystals, vdW solids, and other multi-cluster packings), the volume-drift and diffusivity thresholds may be scaled upward by a configurable factor; the frozen benchmark uses scale $1.0$ (no adjustment).

\subsubsection{Diagnostics}

Structural diagnostics (RMSD, bond retention, coordination numbers, and thermal drift metrics) are recorded along each trajectory but \emph{do not} enter pass/fail.
They support offline audits only.

\subsection{From accurate to tractable}
\label{sup:md-speedup}

The starting MD procedure used a heavier MLIP, higher-precision arithmetic, larger supercells, and longer trajectories and grace periods than the frozen screen.
That setup separated melting-temperature bands well but was too slow for scoring thousands of generated crystals under the proposed budget.
We therefore retuned compute while holding the scientific criterion fixed: keep separating solids that fail at $50$~K, pass $50$~K and fail $300$~K, pass $300$~K and fail $600$~K, or pass all three.
The locked cheap screen uses a lighter MLIP, reduced-precision force evaluation, smaller supercells (order $60$--$128$ atoms), and the shortened NPT durations and equilibration grace periods in the table above.
Taken together these choices are about $25\times$ faster than the procedure we started from, at the cost of accepting residual errors concentrated on cryogens and soft molecular solids (Section~\ref{sup:md-holdout}).
Phonon meshes and hull cuts were left at their conventional thresholds; only the MD kinetic screen was retuned for speed.

\subsection{Catalogs and accuracy}
\label{sup:md-holdout}

Known elemental and binary solids from different structural families were grouped by melting-temperature band (fail at $50$~K; pass $50$~K and fail $300$~K; pass $300$~K and fail $600$~K; pass all three) and split into two disjoint $100$-crystal catalogs: one for tuning criteria and compute budget, and one as hold-out validation of the frozen screen.
At each temperature the ground-truth label is whether the solid is expected to survive that stage of the melting ladder, and the screen prediction is whether the frozen NPT criteria pass.
Tables~\ref{tab:md-tuning-confusion} and~\ref{tab:md-holdout-confusion} report the corresponding confusion counts (TP, TN, FP, FN) on the tuning and hold-out catalogs; overall accuracies are $0.93$ / $0.90$ / $0.99$ (tuning) and $0.84$ / $0.88$ / $0.97$ (hold-out) at $50$ / $300$ / $600$~K.

\begin{table}[ht]
\caption{Confusion counts for the NPT screen on the tuning catalog ($100$ known solids).
TP/TN: screen agrees with the melting-band label (survive / fail); FP: screen passes a solid expected to fail; FN: screen fails a solid expected to survive.}
\label{tab:md-tuning-confusion}
\centering
\begin{small}
\setlength{\tabcolsep}{4pt}
\begin{tabular*}{0.55\linewidth}{@{}l@{\extracolsep{\fill}}cccc@{}}
\toprule
Temperature & TP & TN & FP & FN \\
\midrule
$50$~K & $70$ & $23$ & $2$ & $5$ \\
$300$~K & $41$ & $49$ & $1$ & $9$ \\
$600$~K & $25$ & $74$ & $1$ & $0$ \\
\bottomrule
\end{tabular*}
\end{small}
\end{table}

\begin{table}[ht]
\caption{Confusion counts for the NPT screen on the hold-out catalog ($100$ known solids, disjoint from Table~\ref{tab:md-tuning-confusion}).
Columns as in Table~\ref{tab:md-tuning-confusion}.}
\label{tab:md-holdout-confusion}
\centering
\begin{small}
\setlength{\tabcolsep}{4pt}
\begin{tabular*}{0.55\linewidth}{@{}l@{\extracolsep{\fill}}cccc@{}}
\toprule
Temperature & TP & TN & FP & FN \\
\midrule
$50$~K & $66$ & $18$ & $7$ & $9$ \\
$300$~K & $39$ & $49$ & $1$ & $11$ \\
$600$~K & $24$ & $73$ & $2$ & $1$ \\
\bottomrule
\end{tabular*}
\end{small}
\end{table}

Errors concentrate on cryogens (Ne, Ar, H$_2$, He) and on soft molecular/vdW solids (S, I$_2$, Cl$_2$, Br$_2$), while refractory networks (diamond-like, rocksalt carbides/nitrides, close-packed metals) are recovered.
Superheating near $T_{\mathrm{m}}\approx 600$~K limits the $600$~K stage and is accepted rather than repaired by a longer trajectory.
The screen is a cheap filter for the accepted set, not a melting-point predictor.

\section{Crystal kernels: calibration}
\label{sup:kernel-calibration}

Section~\ref{sec:kernels} names the two kernels and the collapse-calibration idea; Section~\ref{sec:dataset-score} defines $\MMD$ and the form readout~\eqref{eq:form} used as the matching form term.
This appendix freezes the suite that implements that test, the estimators (including bagged log-ridge / $\pi^2$ least squares), and the fitted parameters.
None of these quantities is refit on generator outputs.

\subsection{Frozen suite}
\label{sup:collapse-suite}

The pool is $2500$ crystals drawn from MP-20 train~\citep{xiecrystal}.
Each probe compares two index sets of size $|P|=|Q|=200$.
The bagged calibration suites used below contain $5$ null probes and $180$ collapse probes: nine ladders at four grades, with continuous cores replicated $n_{\mathrm{rep}}=5$ times inside each suite.

On that pool, each probe mixes the pool law $F$ with an extreme core $L$,
\begin{equation}
\label{eq:collapse-mix}
P_{\pi}=(1-\pi)F+\pi L,
\end{equation}
so that for any kernel $\MMD^2(P_{\pi},F)=\pi^2\MMD^2(L,F)$: the mixture weight sets a definite severity target.
A collapse probe for ladder $\ell$ and grade $f\in\{0.75,0.50,0.25,0.05\}$ uses~\eqref{eq:collapse-mix} with locked core $L_{\ell}$: $Q$ is a pool subsample (a draw from $F$), and $P$ is a finite mixture with $\mathrm{round}(200\,\pi)$ draws from $L_{\ell}$ and the rest from the pool.
Because $\MMD^2(P_{\pi},F)=\pi^2 C_{\ell}$ with $C_{\ell}=\MMD^2(L_{\ell},F)$ for any kernel, the mixture weight is set to
\begin{equation}
\label{eq:pi-from-target}
\pi^2
=
\frac{1-f}{0.95}.
\end{equation}
Once channel weights (or the embedding scale) normalize $C_{\ell}$ to $0.95$, every grade of that ladder has a definite form target.
The cores themselves are extreme subsets of the pool:
\begin{itemize}
    \item \textbf{Discrete ladders} (atom count, element count, crystal system): $L$ is the modal value of that coordinate on the pool.
    \item \textbf{Scalar packing ladders} (density, cell anisotropy, minimum internuclear distance, packing fraction): $L$ is a central sliver $|x-c|\le 0.015\,\mathrm{IQR}(x)$, with $c$ drawn in the inter-quantile range $[q_{20},q_{80}]$ (redrawn per replication).
    \item \textbf{Vector ladders} (cell metric, composition statistics): $L$ is a $k$-nearest-neighbour ball ($k=25$) in the pool-standardized feature (redrawn per replication).
    The ball centre is chosen among random candidates to minimize total-variation shift of the three discrete coordinates, so the ball isolates the vector channel rather than confounding a discrete ladder.
\end{itemize}
Joint (dependence) locks are not in the suite: at pool size $2500$ the conditional groups are too small for a stable target.

\subsection{Estimator and form error}
\label{sup:kernel-estimator}

$\MMD^2$ is the unbiased $U$-statistic~\citep{gretton2012kernel}; the clip in~\eqref{eq:form} absorbs the small negatives that a $U$-statistic can take under the null.
The diagnostic reported for a frozen fit is the mean absolute form error (MAE) $\mathrm{mean}\,|f-\mathrm{target}|$ over collapse probes; it is not the selection objective for either default kernel (Sections~\ref{sup:physical-fit} and~\ref{sup:embedding-fit}).

\subsection{Physical kernel}
\label{sup:physical-fit}

Each channel is an RBF on a pool-standardized encoding, as in~\eqref{eq:physical-kernel} for $\kappa_{\mathrm{phys}}$.
Crystal system is encoded as the $\log$ of the lattice point-group order $(2,4,8,16,12,24,48)$ for triclinic through cubic.
Atom count (and the other geometry channels) is taken on the \emph{primitive} cell passed into the kernel: generated and reference crystals are represented as primitives before feature extraction, so the discrete atom-count ladder is not confounded by conventional or supercell representations.
Lengthscales stay at the pool median heuristic (no discrete bandwidth grid).
Because $\MMD^2$ is linear in the channel weights, the fit targets the $\pi^2$ grade profile per ladder: a through-origin regression yields a sensitivity row $\widehat C_{\ell}$, and nonnegative weights are solved by log-ridge toward equal log-weights (ridge fraction $0.1$ of $\mathrm{mean}\,\mathrm{diag}(\widehat C^\top\widehat C)$), which keeps every channel strictly positive.
To reduce dependence on a single core draw, each continuous ladder is replicated with $n_{\mathrm{rep}}=5$ independent cores inside a suite, and the final weight vector is the average of $n_{\mathrm{bag}}=5$ such log-ridge fits on suite redraws.
Element-count receives the largest weight, as required by the $\pi^2$ scaling~\eqref{eq:pi-from-target} of that ladder.

On the five bag-member suites the bagged $\kappa_{\mathrm{phys}}$ has mean MAE $0.184$ (Table~\ref{tab:kernel-calibration}).
Bagging was chosen for ranking stability of $\ScoreMatch$ under suite redraws.

\subsection{Embedding kernel}
\label{sup:embedding-fit}

The embedding is the mean of final-layer node features of a frozen MACE-MP-medium network~\citep{batatia2022mace}.
The object-level MD screen uses MACE-small; the two checkpoints are not interchangeable.
Features are pool $z$-scored (no $\ell_2$ normalization).
The RBF kernel
\[
\kappa_{\mathrm{embed}}(x,x')=w\,\exp\bigl(-\|z(x)-z(x')\|^2/(2\ell^2)\bigr)
\]
has lengthscale $\ell$ frozen at the pool median heuristic and a single free scale $w$, with $\MMD^2$ linear in $w$.
That scale is frozen by bagged $\pi^2$ least squares on the same replicated collapse suites used for $\kappa_{\mathrm{phys}}$ ($n_{\mathrm{rep}}=5$, $n_{\mathrm{bag}}=5$): a scalar fit, not the multi-channel log-ridge used for physical weights.

At $\ell\approx 22.27$ and $w\approx 15.92$ the bagged $\kappa_{\mathrm{embed}}$ has mean MAE $0.343$ (Table~\ref{tab:kernel-calibration}).
It follows continuous geometric ladders more than discrete or compositional collapse: atom-count, element-count, crystal-system, and composition-statistic probes remain poorly calibrated even after scaling, and composition-ball collapse still saturates $\MMD$ on many grades.
That failure mode is why Section~\ref{sec:kernels} introduces $\kappa_{\mathrm{embed}}$ first and then adds $\kappa_{\mathrm{phys}}$ as a complementary collapse meter rather than replacing MACE.
The two kernels are therefore not interchangeable.

\begin{table}[ht]
\caption{Collapse-suite calibration on the frozen MP-20 pool ($2500$ crystals).
MAE is the mean absolute form error $|\mathrm{form}-\mathrm{target}|$ over collapse probes on bag-member suites ($180$ probes each; mean over $n_{\mathrm{bag}}=5$ members of a bagged fit with $n_{\mathrm{rep}}=5$).}
\label{tab:kernel-calibration}
\centering
\begin{small}
\setlength{\tabcolsep}{4pt}
\begin{tabular*}{0.5\linewidth}{@{}l@{\extracolsep{\fill}}c@{}}
\toprule
Kernel & MAE \\
\midrule
Physical, bagged & $0.184$ \\
Embedding, bagged ($w\approx 15.92$) & $0.343$ \\
\bottomrule
\end{tabular*}
\end{small}
\end{table}

\subsection{Stability under alternate collapse constructions}
\label{sup:collapse-severity}

The official suite fixes one way to realize mild$\to$severe collapse (mixture onto a locked core with forms $0.75/0.50/0.25/0.05$).
To check that $\ScoreMatch$ rankings are not an artefact of that choice, the same bagged log-ridge procedure is refit on severity-matched constructions that change the \emph{geometry} of the collapse while keeping a comparable punishment ladder: softer or harsher top-$k$ mode unions, cores that never reach a single-mode Dirac, and a shifted mixture form grid.
Table~\ref{tab:collapse-severity-ranks} reports dense ranks under $t=2\hat\sigma$ for each construction.
Crystalite remains rank~$1$ throughout; the leading group (DiffCSP++, MiAD, FlowMM, Wyformer) stays contiguous.
Across the five severity-matched constructions (excluding a deliberately non-matched top$+$tail variant), only $2/100$ model$\times$construction pairs produce disjoint position intervals, and the mean dense-rank spread is $0.60$.

\begin{table}[ht]
\caption{Physical $\ScoreMatch$ dense ranks under severity-matched collapse constructions (same bagged log-ridge fit, $t=2\hat\sigma$ per construction; post-relaxation novelty filter). ``Original'' is the official mixture suite (forms $0.75/0.50/0.25/0.05$). The other columns change how mild$\to$severe collapse is realized (top-$k$ mode unions, shifted form grids, never-Dirac cores, or a shifted mixture grid) while keeping a comparable punishment ladder.}
\label{tab:collapse-severity-ranks}
\centering
\begin{small}
\setlength{\tabcolsep}{4pt}
\begin{tabular*}{0.8\linewidth}{@{}l@{\extracolsep{\fill}}ccccc@{}}
\toprule
Model & Original & Soft top-$k$ & Harsh top-$k$ & No-Dirac & Mix shifted \\
\midrule
Crystalite & $1.0$ & $1.0$ & $1.0$ & $1.0$ & $1.0$ \\
MiAD & $2.0$ & $3.0$ & $3.0$ & $2.0$ & $2.0$ \\
DiffCSP++ & $2.0$ & $2.0$ & $2.0$ & $2.0$ & $2.0$ \\
Wyformer-DiffCSP++ & $2.0$ & $2.0$ & $2.0$ & $2.0$ & $2.0$ \\
FlowMM & $2.0$ & $2.0$ & $3.0$ & $2.0$ & $3.0$ \\
MatterGen & $3.0$ & $3.0$ & $4.0$ & $3.0$ & $3.0$ \\
DiffCSP & $3.0$ & $4.0$ & $4.0$ & $4.0$ & $4.0$ \\
SymmCD & $4.0$ & $4.0$ & $4.0$ & $4.0$ & $4.0$ \\
OMatG & $4.0$ & $4.0$ & $4.0$ & $3.0$ & $5.0$ \\
CrystalDiT & $5.0$ & $5.0$ & $5.0$ & $4.0$ & $6.0$ \\
\bottomrule
\end{tabular*}
\end{small}
\end{table}

\subsection{Discovery Gram}
\label{sup:foundation-sigma}

Matching and discovery share the DatasetScore kernel ($\kappa_{\mathrm{embed}}$ or $\kappa_{\mathrm{phys}}$), then read its Gram differently (Section~\ref{sec:foundation-score} states only that the physical Gram is sharpened; this subsection freezes the map).
The discovery Gram starts from the diagonally normalized matrix $\kappa_0$ with $\kappa_0(x,x)=1$.
An optional sharpening
\begin{equation}
\label{eq:foundation-sigma}
\kappa_F(x,y)=\exp\bigl(\sigma(\kappa_0(x,y)-1)\bigr)
\end{equation}
controls the size of a typical mode under the $e^{-1}$ cutoff $\kappa_F\ge e^{-1}$.

\paragraph{Why a mode-size map is needed.}
After bagged calibration, $\kappa_{\mathrm{embed}}$ already separates modes on the identity map ($\sigma=0$): off-diagonal similarities are small, and Vendi of accepted sets is informative without further sharpening.
$\kappa_{\mathrm{phys}}$, by contrast, remains soft on the same pool: a typical crystal's $e^{-1}$-neighbourhood covers about $97\%$ of a calibration subsample at $\sigma=0$, so nearly every pair looks ``near'' and Vendi collapses.
The switch between kernels should then be a change of \emph{which} geometric information is measured, not a change of the implicit mode-size convention.

\paragraph{Unified rule.}
We therefore fit $\sigma$ by a mode-size cap that is kernel-agnostic:
a typical pool crystal must be far from at least a fraction $p$ of the pool, i.e.\ the median over $x$ of
\[
\frac{\#\{y\neq x:\kappa_F(x,y)\ge e^{-1}\}}{n-1}
\]
must be at most $1-p$.
For each of ten random pool subsamples of size $400$, binary search finds the smallest such $\sigma$; the packaged value is the average over those draws.
far95\% ($p=0.95$, median neighbourhood $\le 5\%$) is the default: $\sigma$ is fit exclusively from reference-pool geometry and frozen before any generator is scored ($\sigma\approx 12.37$ on the MP-20 pack).
far90\% and far99\% are sensitivity checks (Table~\ref{tab:mode-size-foundation}): absolute scores move, but the physical-only order is stable (DiffCSP++ first, MiAD last).
$\kappa_{\mathrm{embed}}$ keeps $\sigma=0$ because the mode-size rule is already satisfied; $\kappa_{\mathrm{phys}}$ uses the far95\% pack.

\paragraph{Alex-MP-20 packs.}
Block~2 of Section~\ref{sec:cohorts} scores models trained on Alex-MP-20, so the kernels are refit on that training set: the same bagged log-ridge / bagged $\pi^2$ / far95\% protocol on a fresh draw of $2500$ crystals from Alex-MP-20 train~\citep{zeni2025generative} (separate packs; the MP-20 fits above are not reused).
Bag-member mean MAE is $0.147$ for the physical kernel and $0.359$ for Embedding at $\ell\approx 21.89$, $w\approx 19.36$; the Alex far95\% map gives $\sigma\approx 7.00$ (MACE identity).
Data-side spacegroups for Alex-MP-20 are computed with the same $\texttt{SpacegroupAnalyzer}$ path as generated crystals and stored in the data caches (not read from CSV).

A median-heuristic bandwidth $\sigma=1/(1-m)$ ($m$ the median off-diagonal of $\kappa_0$) was evaluated earlier and rejected for this soft physical Gram: it is too weak to meet any of the $10\%/5\%/1\%$ caps.

\begin{table}[ht]
\caption{Physical discovery scores under the mode-size foundation map at three far-fractions (MP-20 block; $N=10{,}000$, post-relaxation novelty filter). $\sigma$ is the average over ten random pool subsamples of size $400$; ranks are $t=2\hat\sigma$ dense ranks on physical $\ScoreDisc$ alone (no MACE, no $\ScoreMatch$). far95\% is the default (Appendix~\ref{sup:foundation-sigma}): fit on the reference pool only, frozen before generator scoring; typical $e^{-1}$-neighbourhood $\le 5\%$ of the pool. Order is stable across caps; DiffCSP++ leads and MiAD is last in every column.}
\label{tab:mode-size-foundation}
\centering
\begin{small}
\setlength{\tabcolsep}{4pt}
\begin{tabular*}{0.8\linewidth}{@{}l@{\extracolsep{\fill}}cccccc@{}}
\toprule
 & \multicolumn{2}{c}{far90\% ($\sigma{=}8.98$)} & \multicolumn{2}{c}{far95\% ($\sigma{=}12.37$)} & \multicolumn{2}{c}{far99\% ($\sigma{=}23.47$)} \\
\cmidrule(lr){2-3} \cmidrule(lr){4-5} \cmidrule(lr){6-7}
Model & $\ScoreDisc$ & rk & $\ScoreDisc$ & rk & $\ScoreDisc$ & rk \\
\midrule
DiffCSP++ & $0.078$ & $1.0$ & $0.121$ & $1.0$ & $0.250$ & $1.0$ \\
SymmCD & $0.071$ & $2.0$ & $0.107$ & $2.0$ & $0.212$ & $4.0$ \\
DiffCSP & $0.068$ & $2.0$ & $0.107$ & $2.0$ & $0.230$ & $3.0$ \\
MatterGen & $0.066$ & $3.0$ & $0.106$ & $2.0$ & $0.239$ & $2.0$ \\
Wyformer-DiffCSP++ & $0.063$ & $3.0$ & $0.099$ & $3.0$ & $0.211$ & $4.0$ \\
Crystalite & $0.057$ & $4.0$ & $0.091$ & $4.0$ & $0.203$ & $5.0$ \\
FlowMM & $0.054$ & $4.0$ & $0.087$ & $4.0$ & $0.199$ & $5.0$ \\
OMatG & $0.051$ & $5.0$ & $0.082$ & $5.0$ & $0.185$ & $6.0$ \\
CrystalDiT & $0.049$ & $5.0$ & $0.077$ & $6.0$ & $0.162$ & $7.0$ \\
MiAD & $0.040$ & $6.0$ & $0.065$ & $7.0$ & $0.153$ & $8.0$ \\
\bottomrule
\end{tabular*}
\end{small}
\end{table}

\section{Reproducibility details}
\label{sup:reproducibility}

This appendix collects the protocol details behind the rankings (Section~\ref{sec:rankings}) and the variability study (Section~\ref{sec:variability}).

\paragraph{Evaluation subsets.}
Each ranking starts from one evaluated subset per model: up to $n=1000$ crystals drawn from the novel-eligible pool of the $N=10{,}000$-crystal dump, then prerelaxed with the shared MLIP panel (Appendix~\ref{sup:clash-prerelax}).
Novelty versus $D$ is assessed twice: on the emitted geometry ($\rho_{\mathrm{pre}}$) and again on the prerelaxed geometry within this subset ($\rho_{\mathrm{post}}$).
The headline factor is $\rho=\rho_{\mathrm{pre}}\cdot\rho_{\mathrm{post}}$; crystals that match $D$ only after prerelaxation are dropped from the evaluated subset before stability rates, form, and Vendi are computed, so the final evaluated size can be strictly less than $1000$ (e.g.\ CrystalDiT retains $884$).
Table~\ref{tab:rho-postrelax} lists $\rho_{\mathrm{pre}}$, $\rho_{\mathrm{post}}$, and $\rho$ for every ranked model; CrystalDiT is the outlier ($\rho_{\mathrm{post}}=0.884$, 116/1000 leaks).
The reference corpus is subsampled at the same sizes, and the MP-20 data cache is drawn consistently with that subset.

\begin{table}[ht]
\caption{Novelty factor $\rho$: emitted rate $\rho_{\mathrm{pre}}=\Pr_G(V{=}1,N_D{=}1)$ on $N{=}10{,}000$, retention $\rho_{\mathrm{post}}$ on the $n{=}1000$ prerelaxed eval subset (StructureMatcher vs raw $D$), and $\rho=\rho_{\mathrm{pre}}\cdot\rho_{\mathrm{post}}$ used in both scores. CrystalDiT loses $11.6\%$ of pre-novel eval crystals after prerelax (116/1000).}
\label{tab:rho-postrelax}
\centering
\begin{small}
\begin{tabular}{lrrr}
\toprule
Model & $\rho_{\mathrm{pre}}$ & $\rho_{\mathrm{post}}$ & $\rho$ \\
\midrule
\multicolumn{4}{l}{\itshape MP-20} \\
Crystalite & $0.822$ & $0.999$ & $0.821$ \\
DiffCSP++ & $0.974$ & $1.000$ & $0.974$ \\
MiAD & $0.742$ & $0.998$ & $0.740$ \\
MatterGen & $0.936$ & $1.000$ & $0.936$ \\
DiffCSP & $0.925$ & $0.999$ & $0.924$ \\
FlowMM & $0.909$ & $0.982$ & $0.893$ \\
CrystalDiT & $0.696$ & $\underline{0.884}$ & $0.615$ \\
Wyformer-DiffCSP++ & $0.973$ & $1.000$ & $0.973$ \\
SymmCD & $0.952$ & $0.994$ & $0.946$ \\
OMatG & $0.824$ & $0.962$ & $0.793$ \\
\midrule
\multicolumn{4}{l}{\itshape Alex-MP-20} \\
MiAD & $0.681$ & $1.000$ & $0.681$ \\
MatterGen & $0.730$ & $0.999$ & $0.729$ \\
\bottomrule
\end{tabular}
\end{small}
\end{table}

\paragraph{Tie scale.}
The ranking resolution $t=2\hat\sigma$ uses $\hat\sigma$ estimated on MatterGen: five evaluated subsets of the same $10{,}000$-crystal dump, reusing stability labels and holding the default MP-20 data cache fixed.
Under the bagged kernels and the far95\% physical discovery map, the sample standard deviations are $\hat\sigma=0.0288$ (physical $\ScoreMatch$), $0.0234$ (Embedding $\ScoreMatch$), $0.0022$ (physical $\ScoreDisc$), and $0.0041$ (Embedding $\ScoreDisc$), giving $t=0.058$ and $0.047$ for $\ScoreMatch$ and $t=0.004$ and $0.008$ for $\ScoreDisc$.
The scale is estimated once on one generator and transferred to all models.

\paragraph{Variability table.}
MatterGen $\ScoreMatch$ in Table~\ref{tab:variability} is the mean and sample standard deviation over ten (evaluated-subset, data-cache) pairs sampled from the five subsets and the available caches (five in the smaller block, three in the proposed one), with each subset and each cache appearing at least once.
$\ScoreDisc$ does not use the data cache; its spread is over the five evaluated subsets.
The smaller block uses $N{=}1000$ and $n{=}100$; the proposed block uses $N{=}10{,}000$ and $n{=}1000$.
Both blocks use the bagged DatasetScore kernels; physical $\ScoreDisc$ uses the far95\% mode-size map in both blocks.
The neighbour-gap row is the mean absolute adjacent difference among the top five MP-20 models of Tables~\ref{tab:dataset-ranking} and~\ref{tab:foundation-ranking} (table order), under the smaller protocol in the first block and taken from the ranking tables in the second.
Reported benchmark times (${\approx}6$\,h and ${\approx}60$\,h on one A100) cover the object-level panel at the two scales.

\paragraph{Novelty matcher.}
Novelty versus $D$ (and uniqueness diagnostics) use pymatgen's \texttt{StructureMatcher}~\citep{ong2013python} with the library defaults $\mathtt{ltol}{=}0.2$, $\mathtt{stol}{=}0.3$, $\mathtt{angle\_tol}{=}5^{\circ}$, $\mathtt{primitive\_cell}{=}True$, $\mathtt{scale}{=}True$, and with $\mathtt{attempt\_supercell}{=}False$ and $\mathtt{symmetric}{=}False$ as frozen DISTINCTA overrides.
The first pass runs on generated geometries as emitted against the reference corpus CIFs as stored in $D$; invalid or unreadable outputs are scored non-novel.
The second pass reruns the same matcher on the prerelaxed geometries of the evaluated subset; the product $\rho=\rho_{\mathrm{pre}}\cdot\rho_{\mathrm{post}}$ enters both scores, and structures failing the second pass are excluded from the stability and kernel readouts.

\section{Per-test diagnostics}
\label{sup:per-test-diagnostics}

The ranking tables report only the means over $\mathcal{T}$.
This appendix records the six per-test terms that enter those means, for every model in Tables~\ref{tab:dataset-ranking} and~\ref{tab:foundation-ranking}, under the same dumps ($N{=}10{,}000$, evaluated subset after the post-relaxation novelty filter; Table~\ref{tab:rho-postrelax}) and the same bagged kernels.
In every table below, higher is better.
In the MP-20 block, Tables~\ref{tab:stable-fraction},~\ref{tab:stable-fraction-rho},~\ref{tab:discovery-per-test-phys}, and~\ref{tab:discovery-per-test-mace} bold the column maximum among models (ties included; the $D$ row is excluded); Tables~\ref{tab:form-phys} and~\ref{tab:form-mace} underline the column minimum among models (ties included), because form failures are the clearer diagnostic when many $f_T$ values sit near one.

Table~\ref{tab:stable-fraction} gives the kernel-independent rates $\gamma_T$ (without $\rho$) and the corpus rates $\beta_T$; Table~\ref{tab:stable-fraction-rho} multiplies the same $\gamma_T$ by $\rho=\rho_{\mathrm{pre}}\cdot\rho_{\mathrm{post}}$ (Table~\ref{tab:rho-postrelax}).
The $\mathrm{EaH}_{0}$ and $\mathrm{EaH}_{0.1}$ columns of Table~\ref{tab:stable-fraction-rho} are therefore novel-stable yields under DISTINCTA's MACE hull cuts on the same dumps as Table~\ref{tab:sun-chgnet} (without within-batch uniqueness), and Section~\ref{sec:sun-reorder} uses them as a same-potential check against CHGNet S.U.N.
Tables~\ref{tab:form-phys} and~\ref{tab:form-mace} give the form agreement $f_T$ that multiplies $s_T$ in $\ScoreMatch$; Table~\ref{tab:form-accepted-size} records the accepted-set sizes $m_T$ that enter each MMD (null and size-matched form checks live in Appendix~\ref{sup:form-size}).
Tables~\ref{tab:discovery-per-test-phys} and~\ref{tab:discovery-per-test-mace} give the per-test discovery terms $\rho\cdot\mathrm{VS}_T/n$ whose mean is $\ScoreDisc$; under a collapse-sensitive kernel these are a diversity readout in the same spirit as counting unique stable novel crystals, but with soft mode identity instead of a hard uniqueness cut.

\paragraph{High novel-stable yield with low form or low Vendi.}
A large $\rho\cdot\gamma_T$ means many generated samples clear the object-level gate, but that mass can still be the wrong law for matching ($f_T$ small) or a narrow island for discovery ($\mathrm{VS}_T$ small relative to the accepted size $m_T$).
To compare cells fairly we use absolute losses against the yield scale, not form or Vendi alone.
For matching, $L^{\mathrm{form}}_T=\rho\cdot\gamma_T\,(1-f_T)$ is the novel-stable mass nullified by form disagreement under $\kappa$ (Tables~\ref{tab:stable-fraction-rho} and~\ref{tab:form-phys}).
For discovery, an all-distinct accepted set would give $\mathrm{VS}_T=m_T$ and hence $\rho\cdot\mathrm{VS}_T/n=\rho\cdot\gamma_T$ on the evaluated subset, so
$L^{\mathrm{vendi}}_T=\rho\cdot\gamma_T-\rho\cdot\mathrm{VS}_T/n=\rho\cdot\gamma_T\,(1-\mathrm{VS}_T/m_T)$
is the gap between that yield upper bound and the reported discovery term (Tables~\ref{tab:stable-fraction-rho} and~\ref{tab:discovery-per-test-phys}--\ref{tab:discovery-per-test-mace}; physical $\mathrm{VS}$ uses the far95\% map).
We highlight six MP-20 cells that are severe under these losses while spanning probes, models, and the two score factors (physical kernel unless noted):
\begin{enumerate}
    \item \textbf{SymmCD, $\boldsymbol{\mathrm{Stable}_{50}}$, form:} $L^{\mathrm{form}}{=}0.527$ ($\rho\cdot\gamma_T{=}0.876$, $f_T{=}0.398$): the largest form loss in the block.
    \item \textbf{DiffCSP, $\boldsymbol{\mathrm{Stable}_{300}}$, form:} $L^{\mathrm{form}}{=}0.404$ ($0.822$, $f_T{=}0.508$): the largest form loss at $300$~K.
    \item \textbf{CrystalDiT, $\boldsymbol{\mathrm{EaH}_{0.1}}$, form:} $L^{\mathrm{form}}{=}0.269$ ($0.271$, $f_T{=}0.006$): the largest form loss on either hull cut. On $\mathrm{EaH}_{0}$ under $\kappa_{\mathrm{phys}}$, $f_T{=}0.000$ with $m_T{=}136$ after the post-relaxation filter (Table~\ref{tab:form-accepted-size}) and $\MMD^2{\approx}1.28$, far below the corpus null at any $m$; size matching at $m{=}25$ leaves CrystalDiT worst (mean $0.249$; Appendix~\ref{sup:form-size}). The Embedding column gives $f_T{=}0.929$ on the same $\mathrm{EaH}_{0}$ cell, so this hull-form signal is physical-kernel specific.
    \item \textbf{Wyformer-DiffCSP++, $\boldsymbol{\mathrm{Stable}_{50}}$, Vendi:} $L^{\mathrm{vendi}}{=}0.795$ physically ($0.966$, discovery term $0.171$) and $0.941$ under Embedding: the largest Vendi losses under either kernel.
    \item \textbf{MiAD, Phonon, Vendi:} $L^{\mathrm{vendi}}{=}0.390$ ($0.460$, discovery term $0.070$, $\mathrm{VS}_T/m_T{\approx}0.15$): the largest Phonon Vendi loss; MiAD likewise leads $\boldsymbol{\mathrm{EaH}_{0.1}}$ yield with a large Vendi gap.
    \item \textbf{MatterGen, $\boldsymbol{\mathrm{Stable}_{600}}$, Vendi:} $L^{\mathrm{vendi}}{=}0.538$ ($0.662$, discovery term $0.124$): the largest Vendi loss at $600$~K.
\end{enumerate}
These absolute losses are why means over $\mathcal{T}$ can disagree with a hull- or MD-only yield: form and Vendi remove substantial novel-stable mass across phonon, hull, and temperature probes, not only on a single MD gate.

\begin{table}[ht]
\caption{Per-test stable fractions $\gamma_T=\Pr_G(S_T{=}1\mid V{=}N_D{=}1)$ on the evaluated subset ($N{=}10{,}000$, $n{=}1000$), with the corpus rate $\beta_T=\Pr_D(S_T{=}1)$ as a separate row in each block. These rates omit the novel-rate factor $\rho$ (they are conditional on $V{=}N_D{=}1$) and are kernel-independent; they enter the matching score through $s_T$ (Section~\ref{sec:dataset-score}). Higher is better. In the MP-20 block, bold marks the column maximum among models (ties included; the $D$ row is excluded).}
\label{tab:stable-fraction}
\centering
\begin{small}
\setlength{\tabcolsep}{4pt}
\begin{tabular*}{\linewidth}{@{}l@{\extracolsep{\fill}}cccccc@{}}
\toprule
Model & Phonon & EaH$_{0}$ & EaH$_{0.1}$ & Stable$_{50}$ & Stable$_{300}$ & Stable$_{600}$ \\
\midrule
\multicolumn{7}{@{}l}{\itshape MP-20 ($D=$ MP-20 train)} \\
\midrule
$D$ ($\beta_T$) & $0.684$ & $0.137$ & $0.478$ & $0.999$ & $0.971$ & $0.884$ \\
Crystalite & $0.585$ & $0.103$ & $0.353$ & $0.987$ & $0.935$ & $0.780$ \\
MiAD & $0.621$ & $0.139$ & $\mathbf{0.446}$ & $0.985$ & $\mathbf{0.942}$ & $0.819$ \\
DiffCSP++ & $0.449$ & $0.081$ & $0.267$ & $0.989$ & $0.863$ & $0.664$ \\
MatterGen & $0.485$ & $0.053$ & $0.292$ & $0.988$ & $0.906$ & $0.707$ \\
FlowMM & $0.448$ & $0.056$ & $0.236$ & $0.949$ & $0.866$ & $0.659$ \\
DiffCSP & $0.468$ & $0.073$ & $0.290$ & $0.992$ & $0.889$ & $0.654$ \\
Wyformer-DiffCSP++ & $0.389$ & $0.054$ & $0.189$ & $\mathbf{0.993}$ & $0.796$ & $0.544$ \\
SymmCD & $0.423$ & $0.078$ & $0.256$ & $0.926$ & $0.759$ & $0.550$ \\
CrystalDiT & $\mathbf{0.658}$ & $\mathbf{0.154}$ & $0.440$ & $0.955$ & $0.919$ & $\mathbf{0.826}$ \\
OMatG & $0.465$ & $0.023$ & $0.189$ & $0.979$ & $0.891$ & $0.648$ \\
\midrule
\multicolumn{7}{@{}l}{\itshape Alex-MP-20 ($D=$ Alex-MP-20)} \\
\midrule
$D$ ($\beta_T$) & $0.613$ & $0.153$ & $0.622$ & $0.999$ & $0.965$ & $0.813$ \\
MiAD & $0.584$ & $0.080$ & $0.521$ & $0.970$ & $0.938$ & $0.767$ \\
MatterGen & $0.561$ & $0.075$ & $0.509$ & $0.996$ & $0.930$ & $0.725$ \\
\bottomrule
\end{tabular*}
\end{small}
\end{table}

\begin{table}[ht]
\caption{Per-test novel-stable rates $\rho\cdot\gamma_T$ on the same dumps as Table~\ref{tab:stable-fraction} ($N{=}10{,}000$, evaluated after the post-relaxation novelty filter), with the corpus rate $\beta_T$ repeated for reference (not multiplied by $\rho$). Here $\rho=\rho_{\mathrm{pre}}\cdot\rho_{\mathrm{post}}$ (Table~\ref{tab:rho-postrelax}). Higher is better. In the MP-20 block, bold marks the column maximum among models (ties included; the $D$ row is excluded).}
\label{tab:stable-fraction-rho}
\centering
\begin{small}
\setlength{\tabcolsep}{4pt}
\begin{tabular*}{\linewidth}{@{}l@{\extracolsep{\fill}}cccccc@{}}
\toprule
Model & Phonon & EaH$_{0}$ & EaH$_{0.1}$ & Stable$_{50}$ & Stable$_{300}$ & Stable$_{600}$ \\
\midrule
\multicolumn{7}{@{}l}{\itshape MP-20 ($D=$ MP-20 train)} \\
\midrule
$D$ ($\beta_T$) & $0.684$ & $0.137$ & $0.478$ & $0.999$ & $0.971$ & $0.884$ \\
Crystalite & $\mathbf{0.480}$ & $0.085$ & $0.290$ & $0.811$ & $0.768$ & $0.641$ \\
MiAD & $0.460$ & $\mathbf{0.103}$ & $\mathbf{0.330}$ & $0.729$ & $0.697$ & $0.606$ \\
DiffCSP++ & $0.437$ & $0.079$ & $0.260$ & $0.963$ & $0.841$ & $0.647$ \\
MatterGen & $0.454$ & $0.050$ & $0.273$ & $0.925$ & $\mathbf{0.848}$ & $\mathbf{0.662}$ \\
FlowMM & $0.400$ & $0.050$ & $0.211$ & $0.847$ & $0.773$ & $0.588$ \\
DiffCSP & $0.433$ & $0.068$ & $0.268$ & $0.917$ & $0.822$ & $0.604$ \\
Wyformer-DiffCSP++ & $0.379$ & $0.053$ & $0.184$ & $\mathbf{0.966}$ & $0.775$ & $0.529$ \\
SymmCD & $0.400$ & $0.074$ & $0.242$ & $0.876$ & $0.718$ & $0.521$ \\
CrystalDiT & $0.405$ & $0.095$ & $0.271$ & $0.587$ & $0.565$ & $0.508$ \\
OMatG & $0.368$ & $0.018$ & $0.150$ & $0.776$ & $0.706$ & $0.513$ \\
\midrule
\multicolumn{7}{@{}l}{\itshape Alex-MP-20 ($D=$ Alex-MP-20)} \\
\midrule
$D$ ($\beta_T$) & $0.613$ & $0.153$ & $0.622$ & $0.999$ & $0.965$ & $0.813$ \\
MiAD & $0.398$ & $0.054$ & $0.355$ & $0.660$ & $0.639$ & $0.522$ \\
MatterGen & $0.409$ & $0.055$ & $0.371$ & $0.726$ & $0.678$ & $0.529$ \\
\bottomrule
\end{tabular*}
\end{small}
\end{table}

\begin{table}[ht]
\caption{Accepted-set sizes $m_T$ (generated novel-stable crystals entering the form MMD for test $T$; $N{=}10{,}000$, evaluated after the post-relaxation novelty filter). Corpus-side accepted counts at the same protocol are $m{=}137$ on $\mathrm{EaH}_0$, $684$ on Phonon, and $999$ / $971$ / $884$ on $\mathrm{Stable}_{50/300/600}$. These sizes are kernel-independent.}
\label{tab:form-accepted-size}
\centering
\begin{small}
\setlength{\tabcolsep}{4pt}
\begin{tabular*}{\linewidth}{@{}l@{\extracolsep{\fill}}cccccc@{}}
\toprule
Model & Phonon & EaH$_{0}$ & EaH$_{0.1}$ & Stable$_{50}$ & Stable$_{300}$ & Stable$_{600}$ \\
\midrule
\multicolumn{7}{@{}l}{\itshape MP-20 ($D=$ MP-20 train)} \\
\midrule

Crystalite & $584$ & $103$ & $353$ & $986$ & $934$ & $779$ \\
MiAD & $620$ & $139$ & $445$ & $983$ & $940$ & $817$ \\
DiffCSP++ & $449$ & $81$ & $267$ & $989$ & $863$ & $664$ \\
MatterGen & $485$ & $53$ & $292$ & $988$ & $906$ & $707$ \\
FlowMM & $440$ & $55$ & $232$ & $932$ & $850$ & $647$ \\
DiffCSP & $468$ & $73$ & $290$ & $991$ & $888$ & $653$ \\
Wyformer-DiffCSP++ & $389$ & $54$ & $189$ & $993$ & $796$ & $544$ \\
SymmCD & $420$ & $78$ & $254$ & $920$ & $754$ & $547$ \\
CrystalDiT & $582$ & $136$ & $389$ & $844$ & $812$ & $730$ \\
OMatG & $447$ & $22$ & $182$ & $942$ & $857$ & $623$ \\
\bottomrule
\end{tabular*}
\end{small}
\end{table}

\begin{table}[ht]
\caption{Per-test form agreement $f_T=1-\mathrm{clip}(\mathrm{MMD}^2_{\kappa}(P_T,Q_T),0,1)$ under the physical kernel ($N{=}10{,}000$, post-relax eval subset), the form term of $\ScoreMatch$ in Section~\ref{sec:dataset-score}. Empty accepted sets score $0$. Higher is better. In the MP-20 block, underline marks the column minimum among models (ties included).}
\label{tab:form-phys}
\centering
\begin{small}
\setlength{\tabcolsep}{4pt}
\begin{tabular*}{\linewidth}{@{}l@{\extracolsep{\fill}}cccccc@{}}
\toprule
Model & Phonon & EaH$_{0}$ & EaH$_{0.1}$ & Stable$_{50}$ & Stable$_{300}$ & Stable$_{600}$ \\
\midrule
\multicolumn{7}{@{}l}{\itshape MP-20 ($D=$ MP-20 train)} \\
\midrule
$D$ & $1.000$ & $1.000$ & $1.000$ & $1.000$ & $1.000$ & $1.000$ \\
Crystalite & $0.862$ & $0.893$ & $0.854$ & $0.865$ & $0.871$ & $0.887$ \\
MiAD & $0.834$ & $0.524$ & $0.679$ & $0.824$ & $0.815$ & $0.799$ \\
DiffCSP++ & $0.748$ & $0.945$ & $0.898$ & $0.599$ & $0.610$ & $0.683$ \\
MatterGen & $0.736$ & $1.000$ & $0.783$ & $0.557$ & $0.580$ & $0.658$ \\
FlowMM & $0.767$ & $0.965$ & $0.885$ & $0.696$ & $0.721$ & $0.773$ \\
DiffCSP & $0.614$ & $0.843$ & $0.691$ & $0.494$ & $0.508$ & $0.640$ \\
Wyformer-DiffCSP++ & $0.747$ & $0.975$ & $0.887$ & $0.745$ & $0.783$ & $0.856$ \\
SymmCD & $0.490$ & $0.840$ & $0.785$ & $\underline{0.398}$ & $\underline{0.506}$ & $0.665$ \\
CrystalDiT & $\underline{0.415}$ & $\underline{0.000}$ & $\underline{0.006}$ & $0.622$ & $0.583$ & $\underline{0.544}$ \\
OMatG & $0.754$ & $0.985$ & $0.709$ & $0.648$ & $0.678$ & $0.747$ \\
\midrule
\multicolumn{7}{@{}l}{\itshape Alex-MP-20 ($D=$ Alex-MP-20)} \\
\midrule
$D$ & $1.000$ & $1.000$ & $1.000$ & $1.000$ & $1.000$ & $1.000$ \\
MiAD & $0.864$ & $0.830$ & $0.776$ & $0.828$ & $0.831$ & $0.847$ \\
MatterGen & $0.765$ & $0.725$ & $0.786$ & $0.792$ & $0.815$ & $0.809$ \\
\bottomrule
\end{tabular*}
\end{small}
\end{table}

\begin{table}[ht]
\caption{Per-test form agreement $f_T=1-\mathrm{clip}(\mathrm{MMD}^2_{\kappa}(P_T,Q_T),0,1)$ under the Embedding kernel ($N{=}10{,}000$, post-relax eval subset), the form term of $\ScoreMatch$ in Section~\ref{sec:dataset-score}. Empty accepted sets score $0$. Higher is better. In the MP-20 block, underline marks the column minimum among models (ties included).}
\label{tab:form-mace}
\centering
\begin{small}
\setlength{\tabcolsep}{4pt}
\begin{tabular*}{\linewidth}{@{}l@{\extracolsep{\fill}}cccccc@{}}
\toprule
Model & Phonon & EaH$_{0}$ & EaH$_{0.1}$ & Stable$_{50}$ & Stable$_{300}$ & Stable$_{600}$ \\
\midrule
\multicolumn{7}{@{}l}{\itshape MP-20 ($D=$ MP-20 train)} \\
\midrule
$D$ & $1.000$ & $1.000$ & $1.000$ & $1.000$ & $1.000$ & $1.000$ \\
Crystalite & $0.612$ & $0.999$ & $0.952$ & $0.461$ & $0.500$ & $0.641$ \\
MiAD & $0.918$ & $0.955$ & $0.986$ & $0.810$ & $0.838$ & $0.885$ \\
DiffCSP++ & $0.921$ & $0.990$ & $0.974$ & $0.881$ & $0.909$ & $0.942$ \\
MatterGen & $0.330$ & $0.955$ & $0.719$ & $\underline{0.000}$ & $0.056$ & $0.196$ \\
FlowMM & $\underline{0.000}$ & $0.941$ & $0.726$ & $\underline{0.000}$ & $\underline{0.000}$ & $\underline{0.000}$ \\
DiffCSP & $0.254$ & $0.908$ & $0.883$ & $\underline{0.000}$ & $\underline{0.000}$ & $0.290$ \\
Wyformer-DiffCSP++ & $0.915$ & $0.940$ & $0.950$ & $0.825$ & $0.891$ & $0.927$ \\
SymmCD & $0.909$ & $1.000$ & $0.950$ & $0.827$ & $0.888$ & $0.927$ \\
CrystalDiT & $0.860$ & $0.929$ & $0.928$ & $0.766$ & $0.770$ & $0.848$ \\
OMatG & $\underline{0.000}$ & $\underline{0.424}$ & $\underline{0.458}$ & $\underline{0.000}$ & $\underline{0.000}$ & $\underline{0.000}$ \\
\midrule
\multicolumn{7}{@{}l}{\itshape Alex-MP-20 ($D=$ Alex-MP-20)} \\
\midrule
$D$ & $1.000$ & $1.000$ & $1.000$ & $1.000$ & $1.000$ & $1.000$ \\
MiAD & $0.940$ & $0.943$ & $0.977$ & $0.879$ & $0.886$ & $0.939$ \\
MatterGen & $0.628$ & $0.707$ & $0.735$ & $0.567$ & $0.628$ & $0.645$ \\
\bottomrule
\end{tabular*}
\end{small}
\end{table}

\begin{table}[ht]
\caption{Per-test discovery terms $\rho\cdot\mathrm{VS}_T/n$ under the physical kernel with the far95\% mode-size map (Appendix~\ref{sup:foundation-sigma}). The unweighted mean of these six terms is $\ScoreDisc$ in Table~\ref{tab:foundation-ranking}. Like S.U.N., the term rewards diverse accepted modes rather than raw yield alone. Higher is better. In the MP-20 block, bold marks the column maximum among models (ties included; the $D$ row is excluded).}
\label{tab:discovery-per-test-phys}
\centering
\begin{small}
\setlength{\tabcolsep}{4pt}
\begin{tabular*}{\linewidth}{@{}l@{\extracolsep{\fill}}cccccc@{}}
\toprule
Model & Phonon & EaH$_{0}$ & EaH$_{0.1}$ & Stable$_{50}$ & Stable$_{300}$ & Stable$_{600}$ \\
\midrule
\multicolumn{7}{@{}l}{\itshape MP-20 ($D=$ MP-20 train)} \\
\midrule
$D$ & $0.112$ & $0.040$ & $0.061$ & $0.144$ & $0.138$ & $0.125$ \\
Crystalite & $0.099$ & $0.029$ & $0.053$ & $0.132$ & $0.125$ & $0.106$ \\
MiAD & $0.070$ & $0.018$ & $0.037$ & $0.098$ & $0.092$ & $0.078$ \\
DiffCSP++ & $\mathbf{0.123}$ & $0.024$ & $0.052$ & $\mathbf{0.206}$ & $\mathbf{0.182}$ & $\mathbf{0.141}$ \\
MatterGen & $0.114$ & $0.021$ & $\mathbf{0.059}$ & $0.165$ & $0.151$ & $0.124$ \\
FlowMM & $0.087$ & $0.022$ & $0.048$ & $0.138$ & $0.126$ & $0.103$ \\
DiffCSP & $0.111$ & $0.027$ & $0.058$ & $0.169$ & $0.155$ & $0.123$ \\
Wyformer-DiffCSP++ & $0.109$ & $0.025$ & $0.040$ & $0.171$ & $0.142$ & $0.106$ \\
SymmCD & $0.114$ & $0.025$ & $0.046$ & $0.192$ & $0.157$ & $0.111$ \\
CrystalDiT & $0.084$ & $\mathbf{0.032}$ & $0.047$ & $0.106$ & $0.101$ & $0.091$ \\
OMatG & $0.086$ & $0.014$ & $0.045$ & $0.130$ & $0.122$ & $0.098$ \\
\midrule
\multicolumn{7}{@{}l}{\itshape Alex-MP-20 ($D=$ Alex-MP-20)} \\
\midrule
$D$ & $0.105$ & $0.045$ & $0.085$ & $0.132$ & $0.127$ & $0.108$ \\
MiAD & $0.079$ & $0.025$ & $0.057$ & $0.102$ & $0.098$ & $0.082$ \\
MatterGen & $0.098$ & $0.029$ & $0.075$ & $0.136$ & $0.126$ & $0.105$ \\
\bottomrule
\end{tabular*}
\end{small}
\end{table}

\begin{table}[ht]
\caption{Per-test discovery terms $\rho\cdot\mathrm{VS}_T/n$ under the Embedding kernel with the identity Gram (Appendix~\ref{sup:foundation-sigma}). The unweighted mean of these six terms is $\ScoreDisc$ in Table~\ref{tab:foundation-ranking}. Higher is better. In the MP-20 block, bold marks the column maximum among models (ties included; the $D$ row is excluded).}
\label{tab:discovery-per-test-mace}
\centering
\begin{small}
\setlength{\tabcolsep}{4pt}
\begin{tabular*}{\linewidth}{@{}l@{\extracolsep{\fill}}cccccc@{}}
\toprule
Model & Phonon & EaH$_{0}$ & EaH$_{0.1}$ & Stable$_{50}$ & Stable$_{300}$ & Stable$_{600}$ \\
\midrule
\multicolumn{7}{@{}l}{\itshape MP-20 ($D=$ MP-20 train)} \\
\midrule
$D$ & $0.013$ & $0.007$ & $0.010$ & $0.014$ & $0.014$ & $0.014$ \\
Crystalite & $0.033$ & $\mathbf{0.007}$ & $0.011$ & $0.050$ & $0.046$ & $0.035$ \\
MiAD & $0.017$ & $0.005$ & $0.009$ & $0.025$ & $0.023$ & $0.019$ \\
DiffCSP++ & $0.018$ & $0.005$ & $0.007$ & $0.024$ & $0.021$ & $0.017$ \\
MatterGen & $0.051$ & $\mathbf{0.007}$ & $0.020$ & $0.094$ & $0.083$ & $0.065$ \\
FlowMM & $\mathbf{0.092}$ & $\mathbf{0.007}$ & $0.018$ & $\mathbf{0.182}$ & $\mathbf{0.157}$ & $\mathbf{0.114}$ \\
DiffCSP & $0.051$ & $0.005$ & $0.011$ & $0.104$ & $0.084$ & $0.053$ \\
Wyformer-DiffCSP++ & $0.018$ & $0.006$ & $0.007$ & $0.025$ & $0.021$ & $0.018$ \\
SymmCD & $0.016$ & $0.006$ & $0.007$ & $0.024$ & $0.020$ & $0.014$ \\
CrystalDiT & $0.017$ & $\mathbf{0.007}$ & $0.010$ & $0.024$ & $0.023$ & $0.019$ \\
OMatG & $0.081$ & $\mathbf{0.007}$ & $\mathbf{0.022}$ & $0.175$ & $0.151$ & $0.109$ \\
\midrule
\multicolumn{7}{@{}l}{\itshape Alex-MP-20 ($D=$ Alex-MP-20)} \\
\midrule
$D$ & $0.012$ & $0.007$ & $0.010$ & $0.013$ & $0.013$ & $0.012$ \\
MiAD & $0.013$ & $0.005$ & $0.008$ & $0.018$ & $0.017$ & $0.014$ \\
MatterGen & $0.022$ & $0.008$ & $0.014$ & $0.029$ & $0.026$ & $0.023$ \\
\bottomrule
\end{tabular*}
\end{small}
\end{table}

\clearpage
\section{Form readout and accepted-set size}
\label{sup:form-size}

The form term uses the same clipped unbiased $\MMD^2$ readout as the collapse calibration suite (Appendix~\ref{sup:kernel-calibration}): at small accepted-set sizes the $U$-statistic can take small negative values under a true null, and the one-sided clip maps that variance into upward bias in $f_T$.
On thermodynamic hull probes the accepted counts span roughly $22$--$139$ crystals (Table~\ref{tab:form-accepted-size}), whereas Phonon accepted sets are an order of magnitude larger, so any size-driven clip effect concentrates on the hull columns practitioners weight most.

Table~\ref{tab:form-null-phys} estimates the null form distribution by splitting the corpus accepted pool into two random size-$m$ subsets (40 redraws, physical kernel only).
Mean null $f$ rises toward one as $m$ grows, and a majority of null draws have $\MMD^2{<}0$ at $m{\le}60$ on $\mathrm{EaH}_0$.
Accordingly, $f_T{=}1.000$ for MatterGen ($m_T{=}53$) on $\mathrm{EaH}_0$ in Table~\ref{tab:form-phys} is consistent with null clip mass at those sizes rather than strong evidence of perfect corpus form match; OMatG ($m_T{=}22$, $f_T{=}0.985$) is similarly clip-prone.
By contrast, CrystalDiT's $\mathrm{EaH}_0$ form failure ($f_T{=}0.000$, $m_T{=}136$) survives common-$m$ subsampling (Table~\ref{tab:form-size-matched-eah0}), and Phonon shows no significant Spearman coupling between $\gamma_T$ and $f_T$ at the larger accepted sizes in Table~\ref{tab:form-accepted-size}.
Under the Embedding kernel, $\mathrm{EaH}_0$ shows no inverse yield/form relation across models, so the monotone pattern between $\gamma_T$ and $f_T$ on hull probes in Table~\ref{tab:form-phys} should not be read as a kernel-independent law.

\vspace{-0.05cm}
\begin{table}[ht]
\caption{Null distribution of the physical form readout under corpus-vs-corpus random splits at fixed accepted-set size $m$ (40 redraws; seed fixed). Each draw takes two disjoint size-$m$ subsets of corpus crystals that pass the same test and scores $f=1-\mathrm{clip}(\MMD^2,0,1)$ between them. On $\mathrm{EaH}_0$ the accepted pool has $137$ crystals ($n{=}1000$ data eval); on Phonon it has $684$. Higher $f$ under this null is expected when $m$ is small because the unbiased $\MMD^2$ $U$-statistic is often negative and the one-sided clip in~\eqref{eq:form} maps those draws to $f{=}1$.}
\label{tab:form-null-phys}
\centering
\begin{small}
\setlength{\tabcolsep}{4pt}
\begin{tabular*}{0.85\linewidth}{@{}l@{\extracolsep{\fill}}ccc@{\hspace{1.2em}}ccc@{}}
\toprule
 & \multicolumn{3}{c}{$\mathrm{EaH}_0$ ($m_{\mathrm{pool}}{=}137$)} & \multicolumn{3}{c}{Phonon ($m_{\mathrm{pool}}{=}684$)} \\
\cmidrule(lr){2-4}\cmidrule(lr){5-7}
$m$ & mean $f$ & $\mathrm{P}(\MMD^2{<}0)$ & $\mathrm{P}(f{\ge}0.99)$ & mean $f$ & $\mathrm{P}(\MMD^2{<}0)$ & $\mathrm{P}(f{\ge}0.99)$ \\
\midrule
$10$  & $0.784$ & $0.65$ & $0.68$ & --- & --- & --- \\
$15$  & $0.775$ & $0.57$ & $0.57$ & --- & --- & --- \\
$20$  & $0.878$ & $0.65$ & $0.65$ & --- & --- & --- \\
$25$  & $0.934$ & $0.65$ & $0.70$ & $0.849$ & $0.55$ & $0.57$ \\
$30$  & $0.917$ & $0.57$ & $0.60$ & --- & --- & --- \\
$40$  & $0.941$ & $0.65$ & $0.68$ & --- & --- & --- \\
$50$  & $0.955$ & $0.72$ & $0.78$ & $0.963$ & $0.62$ & $0.65$ \\
$60$  & $0.987$ & $0.65$ & $0.70$ & --- & --- & --- \\
$100$ & --- & --- & --- & $0.977$ & $0.62$ & $0.68$ \\
$150$ & --- & --- & --- & $0.985$ & $0.62$ & $0.68$ \\
$200$ & --- & --- & --- & $0.990$ & $0.68$ & $0.72$ \\
$300$ & --- & --- & --- & $0.992$ & $0.62$ & $0.82$ \\
\bottomrule
\end{tabular*}
\end{small}
\end{table}

\vspace{-0.05cm}
\begin{table}[ht]
\caption{Physical-kernel $\mathrm{EaH}_0$ form after size matching: each model's accepted set and the corpus accepted set are subsampled to a common $m$ (30 redraws) before computing $f_T$ (post-relaxation novelty filter). The full-set column reproduces Table~\ref{tab:form-phys}. OMatG has only $m_T{=}22$ on $\mathrm{EaH}_0$ and is omitted from the $m{=}25$ and $m{=}50$ columns. CrystalDiT remains the lowest form at $m{=}25$ (null mean $0.934$ in Table~\ref{tab:form-null-phys}).}
\label{tab:form-size-matched-eah0}
\centering
\begin{small}
\setlength{\tabcolsep}{4pt}
\begin{tabular*}{0.75\linewidth}{@{}l@{\extracolsep{\fill}}rrrr@{}}
\toprule
Model & $m_T$ & full $f_T$ & $m{=}25$ & $m{=}50$ \\
\midrule
Crystalite & $103$ & $0.893$ & $0.772{\pm}0.303$ & $0.837{\pm}0.151$ \\
MiAD & $139$ & $0.524$ & $0.628{\pm}0.300$ & $0.587{\pm}0.201$ \\
DiffCSP++ & $81$ & $0.945$ & $0.913{\pm}0.137$ & $0.933{\pm}0.072$ \\
MatterGen & $53$ & $1.000$ & $0.967{\pm}0.068$ & $0.997{\pm}0.010$ \\
FlowMM & $55$ & $0.965$ & $0.883{\pm}0.193$ & $0.963{\pm}0.066$ \\
DiffCSP & $73$ & $0.843$ & $0.852{\pm}0.174$ & $0.852{\pm}0.080$ \\
Wyformer-DiffCSP++ & $54$ & $0.975$ & $0.953{\pm}0.080$ & $0.956{\pm}0.048$ \\
SymmCD & $78$ & $0.840$ & $0.795{\pm}0.252$ & $0.853{\pm}0.098$ \\
CrystalDiT & $136$ & $0.000$ & $0.249{\pm}0.294$ & $0.077{\pm}0.147$ \\
OMatG & $22$ & $0.985$ & --- & --- \\
\bottomrule
\end{tabular*}
\end{small}
\end{table}

\clearpage
\section{Hull-only scores (S.U.N.\ / M.S.U.N.\ tests)}
\label{sup:eah-only-scores}

The main rankings average over the full panel $\mathcal{T}$ (phonons, NPT at $50$/$300$/$600$~K, and both hull cuts).
S.U.N.\ and M.S.U.N.\ use only energy-above-hull gates ($E_{\mathrm{hull}}{<}0$ and ${<}0.1$~eV/atom).
This appendix asks what happens if DISTINCTA keeps the same combination rules, kernels, dumps, and $\rho=\rho_{\mathrm{pre}}\cdot\rho_{\mathrm{post}}$, but restricts the mean to the two hull predicates
$\mathcal{T}=\{\mathrm{EaH}_{0},\mathrm{EaH}_{0.1}\}$ (MACE-small cuts on the same dumps as Section~\ref{sec:sun-reorder}; still without within-batch uniqueness).
Phonon and MD flags are ignored; clash gating and the post-relaxation novelty filter are unchanged.
Tables~\ref{tab:dataset-ranking-eah-only} and~\ref{tab:foundation-ranking-eah-only} report the resulting $\ScoreMatch$ and $\ScoreDisc$.
Dense ranks and the Rank column use the same transferred MatterGen $t=2\hat\sigma$ as the full-panel tables (Appendix~\ref{sup:reproducibility}), not a hull-only re-estimate of $\hat\sigma$.

On matching, Crystalite and MiAD share the best Rank ($1.5$): Crystalite leads the physical column and MiAD the Embedding column, so a hull-only panel does not overturn the matching leader set.
CrystalDiT's physical $\ScoreMatch$ collapses to ${\approx}0.002$ (form failure on $\mathrm{EaH}_{0}$; Appendix~\ref{sup:per-test-diagnostics}), while its Embedding score remains mid-table.
On discovery the absolute scores compress (physical values lie in a ${\approx}0.015$ band), and under the transferred $t$ four models share Rank $1.0$ (DiffCSP, Crystalite, MatterGen, CrystalDiT).
MiAD remains outside that top class despite leading CHGNet S.U.N.\ and MACE $\rho\cdot\gamma_{\mathrm{EaH}_{0}}$ (Table~\ref{tab:stable-fraction-rho}): the hull-only $\ScoreDisc$ still multiplies yield by Vendi$/n$, so high novel-stable mass that collapses in the Gram does not lead.
Relative to Tables~\ref{tab:dataset-ranking}--\ref{tab:foundation-ranking}, dropping phonon and MD therefore preserves the matching/S.U.N.\ disagreement in spirit, but softens discovery separation and pulls CrystalDiT into the hull-only discovery tie: evidence that the full panel's temperature and dynamical probes, not only the hull cuts, drive the main-text discovery order.

\begin{table}[H]
\caption{Matching ranking with $\mathcal{T}=\{\mathrm{EaH}_{0},\mathrm{EaH}_{0.1}\}$ only (MACE hull cuts aligned with S.U.N.\ / M.S.U.N.), same dumps, $\rho$, and bagged kernels as Tables~\ref{tab:dataset-ranking}--\ref{tab:foundation-ranking}.
The $D$ row scores dataset $D$ as a generator with $\rho=1$ (not ranked). Ties reuse the transferred MatterGen scale $t=0.058$ (physical) and $t=0.047$ (Embedding).}
\label{tab:dataset-ranking-eah-only}
\centering
\begin{small}
\setlength{\tabcolsep}{4pt}
\begin{tabular*}{0.8\linewidth}{@{}l@{\extracolsep{\fill}}ccc@{}}
\toprule
Model & Physical & Embedding & Rank \\
\midrule
\multicolumn{4}{@{}l}{\itshape MP-20 ($D=$ MP-20 train)} \\
\midrule
$D$ & $1.000$ & $1.000$ & --- \\
Crystalite & $\mathbf{0.535}$ & $0.598$ & $\mathbf{1.5}$ \\
MiAD & $0.425$ & $\mathbf{0.688}$ & $\mathbf{1.5}$ \\
DiffCSP++ & $\mathbf{0.516}$ & $0.550$ & $2.0$ \\
SymmCD & $0.426$ & $0.511$ & $2.5$ \\
DiffCSP & $0.402$ & $0.472$ & $3.0$ \\
MatterGen & $0.405$ & $0.379$ & $3.5$ \\
FlowMM & $0.371$ & $0.332$ & $3.5$ \\
Wyformer-DiffCSP++ & $0.358$ & $0.363$ & $4.0$ \\
CrystalDiT & $0.002$ & $0.513$ & $4.0$ \\
OMatG & $0.176$ & $0.100$ & $5.0$ \\
\midrule
\multicolumn{4}{@{}l}{\itshape Alex-MP-20 ($D=$ Alex-MP-20)} \\
\midrule
$D$ & $1.000$ & $1.000$ & --- \\
MiAD & $\mathbf{0.369}$ & $\mathbf{0.446}$ & $\mathbf{1.0}$ \\
MatterGen & $\mathbf{0.364}$ & $0.346$ & $1.5$ \\
\bottomrule
\end{tabular*}
\end{small}
\end{table}

\raggedbottom
\begin{table}[H]
\caption{Discovery ranking under the same hull-only panel $\mathcal{T}=\{\mathrm{EaH}_{0},\mathrm{EaH}_{0.1}\}$.
The $D$ row scores dataset $D$ as a generator with $\rho=1$ (not ranked). Ties: $t=0.004$ (physical) and $t=0.008$ (Embedding), transferred from the full-panel MatterGen scale.}
\label{tab:foundation-ranking-eah-only}
\centering
\begin{small}
\setlength{\tabcolsep}{4pt}
\begin{tabular*}{0.8\linewidth}{@{}l@{\extracolsep{\fill}}ccc@{}}
\toprule
Model & Physical & Embedding & Rank \\
\midrule
\multicolumn{4}{@{}l}{\itshape MP-20 ($D=$ MP-20 train)} \\
\midrule
$D$ & $0.051$ & $0.009$ & --- \\
DiffCSP & $\mathbf{0.042}$ & $\mathbf{0.008}$ & $\mathbf{1.0}$ \\
Crystalite & $\mathbf{0.041}$ & $\mathbf{0.009}$ & $\mathbf{1.0}$ \\
MatterGen & $\mathbf{0.040}$ & $\mathbf{0.013}$ & $\mathbf{1.0}$ \\
CrystalDiT & $\mathbf{0.039}$ & $\mathbf{0.008}$ & $\mathbf{1.0}$ \\
FlowMM & $0.035$ & $\mathbf{0.013}$ & $1.5$ \\
DiffCSP++ & $0.038$ & $0.006$ & $2.0$ \\
SymmCD & $0.035$ & $0.006$ & $2.0$ \\
OMatG & $0.029$ & $\mathbf{0.014}$ & $2.0$ \\
Wyformer-DiffCSP++ & $0.032$ & $0.006$ & $2.5$ \\
MiAD & $0.027$ & $\mathbf{0.007}$ & $2.5$ \\
\midrule
\multicolumn{4}{@{}l}{\itshape Alex-MP-20 ($D=$ Alex-MP-20)} \\
\midrule
$D$ & $0.065$ & $0.008$ & --- \\
MatterGen & $\mathbf{0.052}$ & $\mathbf{0.011}$ & $\mathbf{1.0}$ \\
MiAD & $0.041$ & $\mathbf{0.006}$ & $1.5$ \\
\bottomrule
\end{tabular*}
\end{small}
\end{table}

\end{document}